\documentclass[11pt]{article}
\usepackage[preprint]{acl}

\usepackage{times}
\usepackage{latexsym}
\usepackage{booktabs}

\usepackage[T1]{fontenc}
\usepackage[utf8]{inputenc}

\usepackage{microtype}

\usepackage{inconsolata}

\usepackage{graphicx}
\usepackage{amsmath}
\usepackage{amssymb}
\usepackage{amsfonts}
\usepackage{mathtools}
\usepackage{bm}

\usepackage{multirow}

\usepackage{subcaption}
\usepackage{tikz}

\usepackage[table]{xcolor}
\definecolor{steerhue}{HTML}{2B4C7E}
\definecolor{losshue}{HTML}{C98A2B}

\usepackage{url}

\usepackage{enumitem}
\newcommand{\neu}{\text{neu}}
\newcommand{\langcal}{\textsc{LangCal}}

\definecolor{valpos}{HTML}{C0392B}
\definecolor{valneg}{HTML}{2C5F9E}
\definecolor{lowres}{HTML}{6B5B7B}

\title{Exploring Shared Emotion Geometry and Cross-Lingual Control\\through Language Calibration}

\newcommand{\samethanks}[1][\value{footnote}]{\footnotemark[#1]}

\author{
    Yu-Ling Liao\thanks{Equal contribution.}\textsuperscript{$\alpha$}\
    Sheng-Lun Wei\samethanks\textsuperscript{$\alpha$$\beta$} \
    Hen-Hsen Huang\textsuperscript{$\beta$}\
    Hsin-Hsi Chen\textsuperscript{$\alpha$$\gamma$}
    \\
    \textsuperscript{$\alpha$}Department of Computer Science and Information Engineering, \\
    National Taiwan University, Taiwan
    \\
    \textsuperscript{$\beta$}Institute of Information Science, Academia Sinica, Taiwan
    \\
    \textsuperscript{$\gamma$}AI Research Center (AINTU), National Taiwan University, Taiwan
    \\
    \texttt{\{ylliao,weisl\}@nlg.csie.ntu.edu.tw},
    \\
    \texttt{hhhuang@iis.sinica.edu.tw,\quad hhchen@ntu.edu.tw}
}

\begin{document}
\maketitle
\begin{abstract}
Does a multilingual language model hold one emotion space or one per language? Across 14 languages and 20 emotions the answer is both. Languages agree on how the emotions relate to one another, yet language identity explains most of the variance among emotion directions. Most of this language effect is a per-language offset, and removing it makes emotion the largest remaining factor in nine of ten models. Subtracting each language's mean, a known label-free mean-centering step that we call Language Calibration (\langcal{}), closes $23\%$ to $37\%$ of the cross-lingual probing gap in all ten models. Applied to the direction inventory, it raises the causal effect of steering with one English direction in all four models we steer, substantially in two, whereas rotating that direction into the target language's own frame raises their cosine to $0.97$ and barely changes behavior. Cross-lingual emotional control therefore improves far more by removing what emotion directions share than by aligning them. Code and data are available \href{https://github.com/ntunlplab/emotion-langcal}{here}.
\end{abstract}

\section{Introduction}

Are emotions universal, or shaped by the language that expresses them? One tradition views emotions as universal, either as discrete basic categories \citep{ekman1992argument} or as shared affective dimensions such as valence and arousal \citep{russell1980circumplex, osgood1975crosscultural}. Another argues that emotions are culturally constructed \citep{barrett2017theory} and that emotion words lack exact cross-lingual equivalents \citep{wierzbicka1999emotions, russell1991culture}. Across 2{,}474 languages, \citet{jackson2019emotion} find evidence for both views, showing that emotion semantics vary with geographic and cultural distance while remaining organized by valence and arousal. Emotion recognition similarly shows both universality and a consistent advantage when judges share the expresser's culture \citep{elfenbein2002universality}.

Multilingual large language models (LLMs) raise an analogous question, whether their internal representations encode affective meaning in a language-general form. Prior work shows that sentiment and emotion can be linearly decoded from hidden states \citep{tigges2023linearrepresentationssentimentlarge, di2025llamas}, and that interventions along an emotion direction can causally shift model behavior \citep{sofroniew2026emotionconceptsfunctionlarge}. However, monolingual evidence cannot distinguish a shared emotion representation from language-specific surface patterns. An English refusal direction transfers across 14 languages with little degradation \citep{wang2025refusal}, whereas multilingual emotion steering has so far relied on a trained intervention module \citep{reichman2026emotionsartthouunderstanding}. We therefore test whether emotion directions transfer directly across languages without additional supervision. Here, \emph{emotion} refers to a functional concept encoded in model activations rather than human subjective experience.

\begin{figure*}[t]
    \centering    \includegraphics[width=0.93\linewidth]{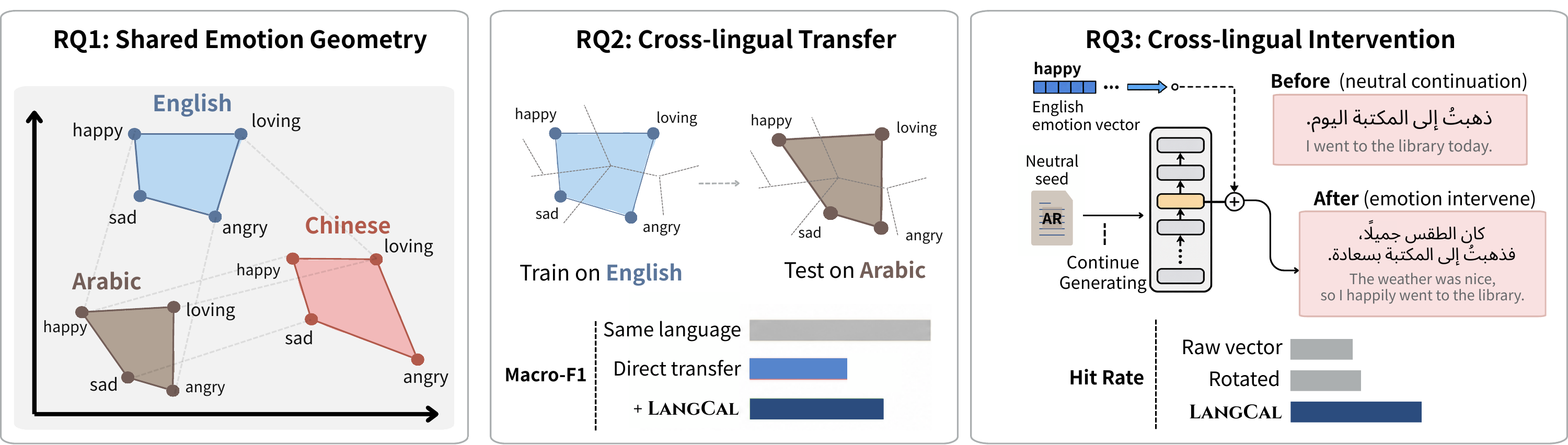}
    \caption{\textbf{Overview of the three research questions.} \textbf{RQ1} asks whether emotion geometry is shared across languages (\S\ref{sec:rq1}), \textbf{RQ2} asks whether emotion probes transfer across languages with and without \langcal{} (\S\ref{sec:rq2}), and \textbf{RQ3} asks whether an emotion vector from one language can steer generation in another (\S\ref{sec:rq3}).}
    \label{fig:overview}
\end{figure*}

We study how ten LLMs represent emotion in model-written narratives across 14 languages through the three research questions outlined in Figure~\ref{fig:overview}. \textbf{RQ1} asks whether emotions share a common representational geometry across languages. \textbf{RQ2} investigates whether language-specific variation can be reduced without labels or training. \textbf{RQ3} tests whether emotion representations learned in one language can causally control behavior in another.
Our contributions are threefold. \textbf{(a)} We show that emotion representations combine a shared relational structure with a language-specific offset, and that removing this offset, which we call \emph{Language Calibration} (\langcal{}), improves label-free cross-lingual readout in every model we test. \textbf{(b)} We show that cross-lingual causal control depends more on what an emotion direction encodes than on its geometric alignment across languages. \textbf{(c)} We release a controlled corpus of 147k model-written narratives spanning 14 languages from six language families, 100 topics, and 20 emotions.

\section{Experimental Setup}
\paragraph{Stimuli.}
We construct a balanced corpus of 147k narratives that crosses the 14 languages listed in Table~\ref{tab:stimulus_languages} with 100 LLM-generated topics $\mathcal{T}$ and the 20 emotions $\mathcal{E}$ listed in Table~\ref{tab:emotion}. For each language--topic--emotion combination, we generate five narratives that convey the emotion through situations, thoughts, and behavior without the emotion word. For each language--topic pair, we also generate five neutral narratives on the same topic as the baseline $\neu$. Gemma-4-31B-IT~\citep{gemmateam2026gemma4technicalreport} is our primary writer, and Section~\ref{sec:stimulus-robustness} shows that the geometry holds with a second writer from another model family, GPT-OSS-120B~\citep{Agarwal2025gptoss120bgptoss20bMC}, and with human-authored text. Appendix~\ref{app:stimulus_generation} describes how the stimuli are generated, translated, filtered, and validated.

\paragraph{Models.}
We evaluate ten instruction-tuned multilingual LLMs, namely Qwen2.5 (3B, 7B;~\citealp{qwen2025qwen25technicalreport}), Qwen3 (0.6B, 1.7B, 4B, 8B;~\citealp{yang2025qwen3technicalreport}), Ministral-3 (8B, 14B;~\citealp{liu2026ministral3}), and Gemma-4 (E2B, E4B;~\citealp{gemmateam2026gemma4technicalreport}). We call them \emph{reader models}, unlike the writers above. Table~\ref{tab:models} reports their layer counts{, hidden dimensions, and target layers}. We index layers by relative depth $l/(L-1)$ and {fix one \emph{target layer} per model}.

\paragraph{Representations.}
\label{sec:activation-extraction}
Let $x^\ell_{c,t,k}$ denote the $k$-th narrative in language $\ell$ for condition $c\in\mathcal{E}\cup\{\neu\}$ and topic $t\in\mathcal{T}$. Each frozen reader processes the raw narrative without its generation prompt or a chat template. At each decoder layer $l$, we mean-pool token states after the opening tokens of each narrative to obtain $h_l(x^\ell_{c,t,k})\in\mathbb{R}^d$. Averaging the five replicates gives the centroid $\bar h^\ell_l(c,t)$. Appendix~\ref{app:model_activation_details} gives the extraction details.

\section{Is Emotion Cross-Lingually Shared?}
\label{sec:rq1}
To answer RQ1, we derive emotion directions for each language and compare their geometry across languages, separating how emotions are organized from where each language sits.

\begin{figure*}[t]
    \centering
    \begin{subfigure}[t]{0.31\linewidth}
        \centering
        \includegraphics[width=\linewidth]{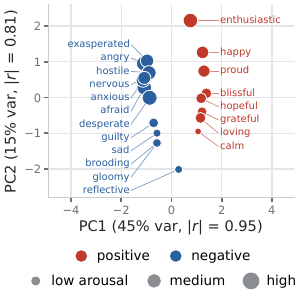}
        \caption{Within-language PCA (English)}
        \label{fig:within-pca}
    \end{subfigure}
    \hfill
    \begin{subfigure}[t]{0.30\linewidth}
        \centering
        \includegraphics[width=\linewidth]{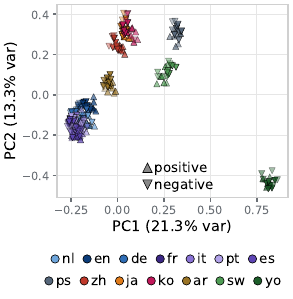}
        \caption{Joint PCA, 14 languages}
        \label{fig:joint-pca-panel}
    \end{subfigure}
    \hfill
    \begin{subfigure}[t]{0.35\linewidth}
        \centering
        \includegraphics[width=\linewidth]{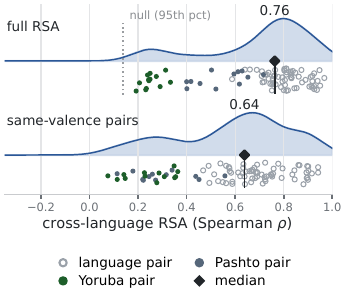}
        \caption{Cross-language RSA}
        \label{fig:valence-control}
    \end{subfigure}
    \caption{
    \textbf{Emotion geometry in Ministral-3 14B is shared but offset by language.}
    \textbf{(a)} Within-language PCA of the 20 English emotion vectors, colored by valence and sized by arousal.
    \textbf{(b)} Joint PCA of all 14 languages, colored by language.
    \textbf{(c)} Cross-language RSA (Spearman $\rho$) for the 91 language pairs over all 190 emotion pairs (top) or same-valence pairs only (bottom), with the permutation null dotted. Figure~\ref{fig:rsa-panel} gives the full matrix.
    {All panels use the target layer at two-thirds depth.}
    }
    \label{fig:joint-pca-rsa}
\end{figure*}

\subsection{Estimating Emotion Directions}
\label{sec:emotion_vector_analysis}

For each language $\ell$, emotion $e$, and layer $l$, we contrast emotional and neutral narratives on the same topic and average across topics,
\[
v^{\ell}_{e,l}=\frac{1}{|\mathcal{T}|}\sum_{t\in\mathcal{T}}\Big[\bar h^{\ell}_{l}(e,t)-\bar h^{\ell}_{l}(\neu,t)\Big].
\]
Because both conditions cover the same topics, this contrast controls for topic and keeps the average shift that the emotion adds. We call the normalized direction $\hat v^{\ell}_{e,l}=v^{\ell}_{e,l}/\|v^{\ell}_{e,l}\|_2$ the emotion vector and estimate it independently for each language and layer. The neutral narratives serve only as the baseline, so each language and layer has 20 emotion vectors, estimated as described in Appendix~\ref{app:model_activation_details}. The geometry analyses below use the target layer.

\subsection{Emotion Geometry Across Languages}
\label{sec:geometry-results}
We illustrate with Ministral-3 14B and report results for all ten models in Appendix~\ref{app:more-results}.

\paragraph{Valence Structures Each Language.}
Within each language, the 20 emotion directions form a low-dimensional affective geometry. In Figure~\ref{fig:within-pca}, the first principal component in English separates positive from negative emotions and correlates with assigned valence at $|r|=0.95$, while the weaker second component loosely tracks arousal. The valence axis generalizes across models, with median $|r|$ over languages ranging from $0.62$ to $0.88$ across the ten models, as reported in Table~\ref{tab:within-affect-corr}.

\paragraph{Shared Shape, Shifted Position.}
When projected jointly, the emotion directions occupy distinct language-specific regions, as shown in Figure~\ref{fig:joint-pca-panel}. Despite this separation, the pairwise distances among emotions remain similar across languages. Representational similarity analysis (RSA)~\citep{kriegeskorte2008representational} over all 190 emotion pairs quantifies this, and Figure~\ref{fig:valence-control} shows significant agreement for all 91 language pairs under the permutation test of Appendix~\ref{app:rsa_valence_control}. Restricting RSA to emotion pairs with the same valence reduces the agreement but leaves it clearly positive for most language pairs, so the shared geometry extends beyond valence. Agreement is strongest among European languages, while Yoruba and Pashto lose most of it once valence is controlled.

\paragraph{Language Effects Are Mostly Offsets.}

The apparent dominance of language reflects where each language lies in activation space more than how it organizes emotion. Language identity accounts for $62.9\%$ of the variance among target-layer emotion vectors, while emotion identity accounts for only $24.1\%$. Subtracting each language mean reverses this pattern, with emotion explaining $65.0\%$ of the remaining variance and the same reversal appearing in nine of the ten models we tested, as shown in Table~\ref{tab:variance-decomposition}. These results suggest that languages differ largely by a language-specific offset, while the underlying emotion structure remains shared.

\begin{figure*}[t]
    \centering
    \includegraphics[width=\linewidth]{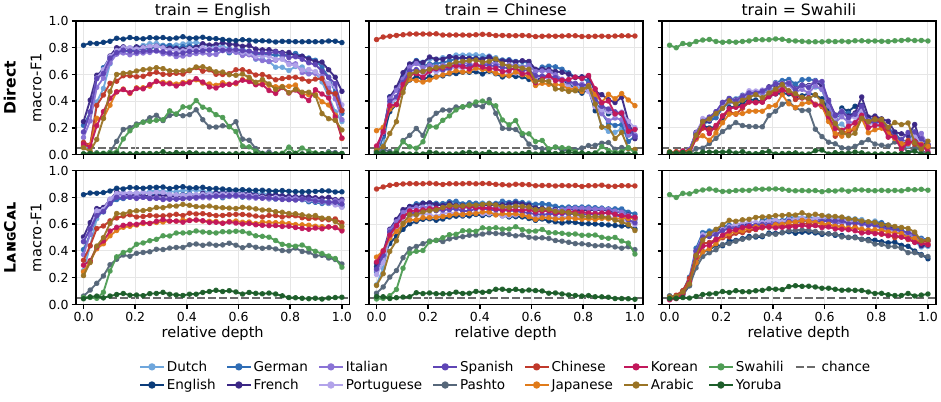}
    \caption{Layerwise cross-lingual emotion probe transfer in Ministral-3 14B. The \textbf{top} row shows direct transfer and the \textbf{bottom} row \langcal{}. Columns indicate training languages, and lines indicate test languages. The dashed line marks chance ($0.05$).
    }
    \label{fig:layerwise-transfer}
\end{figure*}

\section{Does the Offset Block Transfer?}
\label{sec:rq2}

We examine whether the language offsets identified in Section~\ref{sec:rq1} limit cross-language probe transfer.

\subsection{Setup}
\label{sec:linear_probing}
\paragraph{Task.}

We perform 20-way emotion classification, excluding the neutral condition, so chance macro-F1 is $0.05$. Each input is the mean-pooled layer-$l$ activation $h_l(x)$ of a single narrative $x$. We train a separate multinomial logistic-regression probe for each training language and layer.

\begin{table}[t]
\centering
\small
\setlength{\tabcolsep}{3.3pt}
\begin{tabular}{@{}ll c>{\columncolor{steerhue!12}}c c>{\columncolor{steerhue!12}}c}
\toprule
 & & \multicolumn{2}{c}{macro-F1} & \multicolumn{2}{c}{Retention (\%)} \\
\cmidrule(lr){3-4}\cmidrule(l){5-6}
Family & Size & Direct & \langcal{} & Direct & \langcal{}\rule[-4.9pt]{0pt}{0pt} \\
\specialrule{\lightrulewidth}{0pt}{0pt}
\rule{0pt}{10.6pt}Qwen2.5 & 3B & .441 & .612 & 49 & 68 \\
 & 7B & .497 & .593 & 55 & 66 \\
\rule{0pt}{12pt}Qwen3 & 0.6B & .261 & .477 & 30 & 55 \\
 & 1.7B & .445 & .591 & 50 & 66 \\
 & 4B & .492 & .622 & 54 & 68 \\
 & 8B & .520 & .640 & 57 & 70 \\
\rule{0pt}{12pt}Ministral-3 & 8B & .550 & .648 & 61 & 71 \\
 & 14B & .534 & .648 & 59 & 71 \\
\rule{0pt}{12pt}Gemma-4 & E2B & .343 & .501 & 41 & 59 \\
\rule[-4.9pt]{0pt}{0pt} & E4B & .354 & .529 & 42 & 62 \\
\specialrule{\heavyrulewidth}{0pt}{0pt}
\end{tabular}
\caption{Cross-lingual linear probing under direct transfer and after \langcal{}, as medians across language pairs. Retention is cross-language macro-F1 as a share of within-language macro-F1, {which is $0.85$ to $0.91$ against a chance level of $0.05$}.}
\label{tab:probe-summary}
\end{table}

\paragraph{Data and Metric.}
Each of the 14 languages serves as the training language in turn. Probes are trained on 8k narratives from 80 training topics and evaluated on the held-out 20 topics in all 14 languages, with no topic overlap between training and evaluation. This produces 14 within-language pairs that measure decodability and 182 cross-language pairs that measure transfer.
{Every split is balanced over the 20 emotions, and we report macro-F1 so that it stays valid on the imbalanced human-written texts of Section~\ref{sec:stimulus-robustness}.} Table~\ref{tab:probe-summary} summarizes each pair using its median performance across the middle layers, spanning relative depths from $0.2$ to $0.8${, so that no layer is selected on evaluation data}.

\subsection{Direct Transfer Leaves a Gap}
\label{sec:probe-results}
\paragraph{Transfer Is Substantial but Incomplete.}
Table~\ref{tab:probe-summary} shows that direct transfer achieves macro-F1 between $0.26$ and $0.55$ across the ten models, well above the chance level of $0.05$, but retains only $30\%$ to $61\%$ of within-language performance. A decision boundary learned in one language therefore remains informative in another but leaves a substantial transfer gap.

\paragraph{The Gap Is Uneven across Languages.}
The \textbf{top} row of Figure~\ref{fig:layerwise-transfer} shows that transfer peaks in the middle layers but varies markedly across target languages. European languages transfer most strongly, while East Asian languages form a looser cluster, and Pashto, Swahili, and especially Yoruba lag behind. Pashto remains separated from the European cluster despite being Indo-European, showing that genealogy alone does not explain transfer, and model support also bounds transfer. Appendix~\ref{app:probe-all-models} reports the same analysis for all ten models.

\subsection{Closing the Gap with \langcal{}}
\label{sec:centering}

\paragraph{Method.}
{To reduce cross-lingual mismatch, we apply per-language mean-centering, a known operation that makes multilingual encoders more language-neutral~\citep{libovick2019languageneutralmultilingualbert} and sharpens steering vectors~\citep{jorgensen2023improving}. We call its use here \emph{Language Calibration} (\langcal{}). Within each language, it removes the component shared by all the representations being compared and keeps what distinguishes them. Given representations $\{z_i^\ell\}_{i=1}^{N_\ell}$ from language $\ell$, where $z$ stands for the activation $h$ of one narrative in probing and for the mean activation of one emotion in steering (Section~\ref{sec:centered-steering}),
\langcal{} computes}
\[
\bar z^\ell
=
\frac{1}{N_\ell}\sum_{i=1}^{N_\ell}z_i^\ell,
\qquad
\tilde z_i^\ell
=
z_i^\ell-\bar z^\ell.
\]
For linear probing, $z_i^\ell$ is the mean-pooled activation $h_l^\ell(x_i)$ at layer $l$. The source-language mean is estimated from its training split, whereas each target-language mean is estimated from its unlabeled evaluation representations. The probe and all source-fitted parameters remain fixed. Because each split is balanced across emotions, centering removes the component shared across emotion classes while preserving their differences. \langcal{} is therefore label-free but not zero-shot. With the probe fixed, its gain measures how much of the transfer gap is attributable to {the language offset of Section~\ref{sec:rq1}}. Appendix~\ref{app:linear_probe_details} gives the solver, preprocessing, and estimation details.

\begin{table*}[t]
\centering
\footnotesize
\setlength{\tabcolsep}{3pt}
\renewcommand{\arraystretch}{1.15}
\begin{tabular}{@{}ll *{12}{c} @{\hspace{7pt}}cc@{}}
\toprule
Direction & & fr & it & zh & es & de & pt & nl & ja & ar & ko & sw & ps & Mean & $\Delta$ \\
\midrule
\multicolumn{2}{@{}l}{No intervention} & 10 & 7 & 6 & 9 & 8 & 7 & 9 & 5 & 7 & 4 & 6 & 6 & 7 & \\
\midrule
\multirow{2}{*}{Raw} & same & \cellcolor{steerhue!48}37 & \cellcolor{steerhue!35}27 & \cellcolor{steerhue!35}27 & \cellcolor{steerhue!49}38 & \cellcolor{steerhue!40}31 & \cellcolor{steerhue!41}32 & \cellcolor{steerhue!34}26 & \cellcolor{steerhue!30}23 & \cellcolor{steerhue!38}29 & \cellcolor{steerhue!29}22 & \cellcolor{steerhue!28}22 & \cellcolor{steerhue!18}14 & 27 &  \\
 & cross & \cellcolor{steerhue!47}36 & \cellcolor{steerhue!40}31 & \cellcolor{steerhue!30}24 & \cellcolor{steerhue!44}34 & \cellcolor{steerhue!35}27 & \cellcolor{steerhue!35}27 & \cellcolor{steerhue!36}28 & \cellcolor{steerhue!21}16 & \cellcolor{steerhue!35}27 & \cellcolor{steerhue!26}20 & \cellcolor{steerhue!13}10 & \cellcolor{steerhue!17}13 & 24 & \scriptsize$+17$ \\
\midrule
\multirow{2}{*}{Rotated} & same & \cellcolor{steerhue!49}38 & \cellcolor{steerhue!33}25 & \cellcolor{steerhue!36}28 & \cellcolor{steerhue!49}38 & \cellcolor{steerhue!39}30 & \cellcolor{steerhue!38}29 & \cellcolor{steerhue!33}26 & \cellcolor{steerhue!29}22 & \cellcolor{steerhue!37}28 & \cellcolor{steerhue!28}21 & \cellcolor{steerhue!27}21 & \cellcolor{steerhue!17}13 & 27 &  \\
 & cross & \cellcolor{steerhue!45}35 & \cellcolor{steerhue!34}26 & \cellcolor{steerhue!36}28 & \cellcolor{steerhue!50}39 & \cellcolor{steerhue!42}32 & \cellcolor{steerhue!36}28 & \cellcolor{steerhue!32}25 & \cellcolor{steerhue!29}22 & \cellcolor{steerhue!39}30 & \cellcolor{steerhue!31}24 & \cellcolor{steerhue!29}22 & \cellcolor{steerhue!17}13 & 27 & \scriptsize$+20$ \\
\midrule
\multirow{2}{*}{\textsc{LangCal} (Ours)} & same & \cellcolor{steerhue!85}\textcolor{white}{66} & \cellcolor{steerhue!70}\textcolor{white}{54} & \cellcolor{steerhue!80}\textcolor{white}{62} & \cellcolor{steerhue!79}\textcolor{white}{61} & \cellcolor{steerhue!74}\textcolor{white}{57} & \cellcolor{steerhue!69}\textcolor{white}{53} & \cellcolor{steerhue!66}\textcolor{white}{51} & \cellcolor{steerhue!53}\textcolor{white}{41} & \cellcolor{steerhue!52}\textcolor{white}{40} & \cellcolor{steerhue!51}39 & \cellcolor{steerhue!32}25 & \cellcolor{steerhue!17}13 & 47 &  \\
 & cross & \cellcolor{steerhue!89}\textcolor{white}{69} & \cellcolor{steerhue!84}\textcolor{white}{65} & \cellcolor{steerhue!78}\textcolor{white}{60} & \cellcolor{steerhue!74}\textcolor{white}{57} & \cellcolor{steerhue!72}\textcolor{white}{56} & \cellcolor{steerhue!68}\textcolor{white}{52} & \cellcolor{steerhue!67}\textcolor{white}{52} & \cellcolor{steerhue!64}\textcolor{white}{49} & \cellcolor{steerhue!54}\textcolor{white}{42} & \cellcolor{steerhue!51}39 & \cellcolor{steerhue!39}30 & \cellcolor{steerhue!28}21 & \textbf{49} & \scriptsize$\bm{+42}$ \\
\bottomrule
\end{tabular}
\caption{Generation-level emotion-steering hit rates (\%) for Ministral-3 14B. \emph{Same} uses target-language directions, whereas \emph{cross} uses English directions. $\Delta$ denotes the mean cross-language lift over no intervention. Yoruba is excluded by the language-validity criterion in Section~\ref{steer-setup}. The other steered models are reported in Tables~\ref{tab:steering-models} to~\ref{tab-steering-results-gemma-4-E4B-it}.}

\label{tab-steering-results}
\end{table*}

\paragraph{\langcal{} Aligns Cross-Lingual Transfer.}
Compared with direct transfer in the \textbf{top} row, \langcal{} in the \textbf{bottom} row of Figure~\ref{fig:layerwise-transfer} brings most target languages onto a common plateau in the middle layers. Swahili moves markedly toward this shared regime, while Yoruba remains weak. Across all 14 training languages in Ministral-3 14B, \langcal{} improves all 182 cross-language pairs without changing within-language performance, raising median transfer retention from $59\%$ to $71\%$. {Across all ten models in Table~\ref{tab:probe-summary}, \langcal{} closes $23\%$ to $37\%$ of the gap between direct transfer and within-language performance.} Appendix~\ref{app:probe-all-models} provides the full layerwise results. \langcal{} therefore shows that language displacement is not merely geometric but functionally limits cross-lingual readout. Removing it improves transfer in every model tested.

\section{Can Emotion Representations Causally Drive Behavior Across Languages?}
\label{sec:rq3}

Cross-lingual readout does not imply cross-lingual control. We therefore test whether an emotion direction estimated in one language can causally steer generation in another.

\begin{figure*}[t]
    \centering
    \begin{subfigure}[t]{0.31\linewidth}
        \centering
        \includegraphics[width=\linewidth]{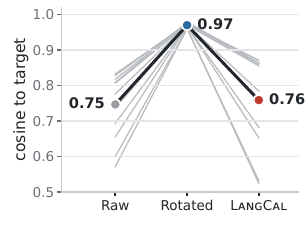}
        \caption{Geometric alignment}
        \label{fig:steering-cosine}
    \end{subfigure}
    \hfill
    \begin{subfigure}[t]{0.31\linewidth}
        \centering
        \includegraphics[width=\linewidth]{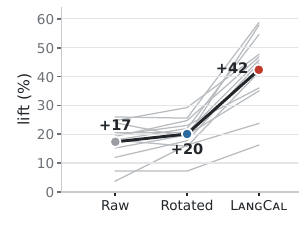}
        \caption{Causal effect}
        \label{fig:steering-lift}
    \end{subfigure}
    \hfill
    \tikz[baseline=0pt]\draw[gray!55, dashed, line width=0.6pt] (0,-0.45cm) -- (0,3.9cm);
    \hfill
    \begin{subfigure}[t]{0.31\linewidth}
        \centering
        \includegraphics[width=\linewidth]{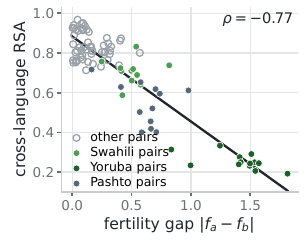}
        \caption{Fertility gap and RSA}
        \label{fig:fertility-rsa}
    \end{subfigure}
    \caption{\textbf{Steering and tokenization in Ministral-3 14B.} \textbf{(a)} Cosine between the English and target-language directions. \textbf{(b)} Cross-language lift over no intervention. Gray lines are the 12 target languages and the dark line is their mean. \textbf{(c)} Cross-language RSA against the fertility gap for the 91 language pairs.}
    \label{fig:steering-dissociation}
\end{figure*}

\subsection{Setup}
\label{steer-setup}

\paragraph{Intervention.}
Following activation-addition methods~\citep{turner2024steeringlanguagemodelsactivation,rimsky-etal-2024-steering}, we add a unit emotion direction $\hat v_e$ to each generated token's residual activation {at the three layers just below two-thirds depth}:
\[
h_l' = h_l + \alpha \lVert h_l\rVert \hat v_e,
\qquad \alpha=0.1.
\]
We estimate directions on training data and steer \textit{happy}, \textit{loving}, \textit{angry}, and \textit{sad} from the same 100 neutral openings per language. Each opening is a four-sentence story beginning that an LLM wrote and an LLM judge rated among the least emotional candidates, translated into every language, held out from direction estimation, and naming no emotion. Table~\ref{tab:steering-prompts} gives the instruction and one opening, and Appendix~\ref{app:steering_prompts} describes the screening.

\paragraph{Conditions and Read-out.}
For each fixed-addition variant, \textit{cross} injects an English direction into generation in a non-English target language, whereas \textit{same} uses that target language's direction. No intervention provides the baseline, and the negated English direction tests directionality. A blinded LLM judge, GPT-OSS-120B~\cite{Agarwal2025gptoss120bgptoss20bMC}, reports the \textit{dominant emotion}, \textit{requested-language validity}, and \textit{fluency} of each continuation, and independent raters confirm its verdicts in Appendix~\ref{app:stimulus-checks}. The primary outcome is \textbf{hit rate}, the proportion of continuations whose dominant emotion matches the steered one. \textbf{Lift} ($\Delta$) is the difference in hit rate from the no-intervention baseline.

\paragraph{Scope and Validity.}
We report Ministral-3 14B in the main text and replicate the experiment on Qwen-3 8B, Qwen-2.5 7B, and Gemma-4 E4B. English is the source language, and the other 13 languages are candidate targets. Because causal comparison requires generation in the requested language, we include a target for a model only when at least half of its no-intervention continuations pass the language-validity judgment. Appendix~\ref{app:steering_details} details the intervention and evaluation, and Appendix~\ref{app:steering-results} reports per-language and replication results.

\subsection{An English Direction Already Steers Other Languages}
\label{sec:fixed-steering}

We first test whether the unmodified English direction transfers without target-language adaptation.

\paragraph{The Transfer Is Causal.}
Table~\ref{tab-steering-results} shows in its \textbf{Raw} column that the unmodified English direction raises the target-emotion hit rate from $0.07$ to $0.24$ across all twelve target languages, spanning multiple language families and writing systems. Table~\ref{tab-steering-appendix} shows that reversing the direction to $-\hat v_e$ instead suppresses the target emotion below the no-intervention baseline in every language. This sign-dependent effect shows that intervening along the English direction can causally change the emotion expressed in other languages.

\paragraph{Geometric Alignment Barely Improves Control.}
We test whether language-specific orientation limits cross-lingual control by fitting an orthogonal map from the English emotion inventory to each target-language inventory using labeled target-language vectors, as detailed in Appendix~\ref{app:steering-directions}. Figure~\ref{fig:steering-dissociation} shows that rotation raises the mean direction cosine to $0.97$, yet the cross-language hit rate rises only from $0.24$ to $0.27$, merely matching same-language raw steering in Table~\ref{tab-steering-results}. Even near-perfect supervised geometric alignment does not translate into a commensurate gain in causal control.
\subsection{Calibrating Steering with \langcal{}}
\label{sec:centered-steering}

\paragraph{Method.}
{For each language, \langcal{} subtracts the mean raw direction from the emotion-direction inventory and renormalizes each residual to keep the intervention magnitude fixed. This is the operation of Section~\ref{sec:centering} applied to the mean activation of each emotion, because all raw directions share the same neutral reference, which cancels in the subtraction. What it removes is therefore not a language offset but the push shared by all 20 emotions, which on its own mostly turns continuations negative, as Appendix~\ref{app:steering-specificity} shows. Rotation instead keeps this component and only changes where a direction points.} In the cross-language condition, the English inventory is calibrated once and transferred unchanged, and Appendix~\ref{app:steering_details} gives the implementation and collinearity analyses.

\paragraph{\langcal{} Improves Cross-Lingual Steering.}
Table~\ref{tab-steering-results} shows that \langcal{} gives the strongest result in Ministral-3 14B, raising the cross-language hit rate to $0.49$ from $0.24$ with the raw directions. In this model the calibrated English direction even steers slightly better on average than the target languages' own directions, suggesting that one high-resource inventory can serve the other languages. Across the four models, \langcal{} gives the highest hit rate among the fixed-addition directions, keeps language validity within $0.02$ of no intervention, and lowers fluency by only $0.11$ to $0.28$ on a five-point scale, as Appendix~\ref{app:steering-results} reports. Steering each of all 20 emotions in Ministral-3 14B, with the judge choosing among all 20, \langcal{} raises the exact-emotion hit rate from $0.11$--$0.15$ to $0.24$--$0.44$ over four target languages, so its gain is not limited to four well-separated emotions, as detailed in Appendix~\ref{app:steering-specificity}.

\begin{table}[t]
\centering
\footnotesize
\setlength{\tabcolsep}{3pt}
\renewcommand{\arraystretch}{1.12}
\begin{tabular*}{\columnwidth}{@{}l@{\hspace{8pt}\extracolsep{\fill}}l ccccc}
\toprule
 & $\alpha$ & 0 & $.05$ & $.1^\dagger$ & $.2$ & $.3$ \\
\midrule
\multirow{2}{*}{Hit Rate} & Raw & \multirow{2}{*}{7} & \cellcolor{steerhue!14}14& \cellcolor{steerhue!24}24& \cellcolor{steerhue!52}\textcolor{white}{52}& \cellcolor{steerhue!65}\textcolor{white}{65}\\
 & \textsc{LangCal} & & \cellcolor{steerhue!21}\textbf{21}& \cellcolor{steerhue!49}\textbf{49}& \cellcolor{steerhue!83}\textbf{\textcolor{white}{83}}& \cellcolor{steerhue!86}\textbf{\textcolor{white}{86}}\\
\midrule
\multirow{2}{*}{\shortstack[l]{Language\\validity}} & Raw & \multirow{2}{*}{98} & \cellcolor{losshue!2}97 & \cellcolor{losshue!9}93 & \cellcolor{losshue!28}85 & \cellcolor{losshue!70}65 \\
 & \textsc{LangCal} & & 98 & \cellcolor{losshue!1}97 & \cellcolor{losshue!11}93 & \cellcolor{losshue!58}71 \\
\midrule
\multirow{2}{*}{Fluency} & Raw & \multirow{2}{*}{4.17} & \cellcolor{losshue!2}4.09 & \cellcolor{losshue!6}3.96 & \cellcolor{losshue!22}3.42 & \cellcolor{losshue!57}2.28 \\
 & \textsc{LangCal} & & \cellcolor{losshue!2}4.12 & \cellcolor{losshue!5}4.01 & \cellcolor{losshue!26}3.30 & \cellcolor{losshue!60}2.16 \\
\bottomrule
\end{tabular*}
\caption{Cross-language steering of Ministral-3 14B against injection strength $\alpha$. Darker blue marks a higher hit rate and amber a larger loss from no intervention.}
\label{tab:alpha-ablation}
\end{table}
\begin{figure*}[t]
    \centering
    \includegraphics[width=\linewidth]{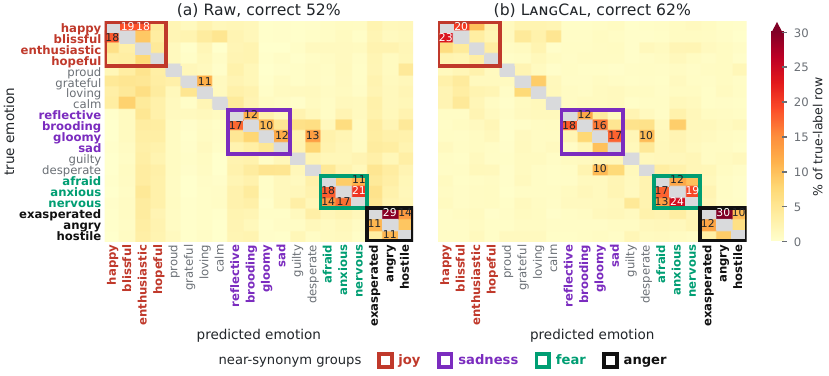}
\caption{Cross-lingual confusion of the emotion probes in Ministral-3 14B. Each cell gives the percentage of texts of the true emotion that the probe assigns to the predicted emotion. The diagonal is left gray, and each panel title gives the share of correct predictions. Boxes mark four near-synonym groups.}
\label{fig:confusion}
\end{figure*}

\paragraph{Geometry and Control Dissociate.}
Figure~\ref{fig:steering-dissociation} shows the opposite pattern for \langcal{}. It leaves the cosine to the target-language direction almost unchanged, at $0.76$ against $0.75$ for the raw direction, but more than doubles the lift. {Its cosine is computed on the emotion-specific part alone, whereas rotation reaches a high cosine mostly by aligning the component that all emotions share.} \langcal{} also improves same-language steering, where no cross-language mismatch exists, {and more than doubles the lift of English directions on English prompts, as Appendix~\ref{app:steering-specificity} shows}. These results show that control depends on what the direction encodes, not on how it matches the target-language frame.

\paragraph{Ablation Study.}
We repeat the cross-language raw and \langcal{} interventions of Ministral-3 14B at $\alpha=0.05$, $0.2$, and $0.3$, with details in Appendix~\ref{app:alpha-ablation}. Raising the strength increases the hit rate of both but lowers language validity from $\alpha=0.2$ onward, as Table~\ref{tab:alpha-ablation} shows. \langcal{} stays ahead at every strength. To match \langcal{} at $\alpha=0.1$, the raw direction needs twice the strength, which lowers its language validity from $93\%$ to $85\%$ while \langcal{} stays at $97\%$.

\section{Discussion}
\subsection{Tokenization Gaps Track Misalignment}
\label{sec:fertility}
Yoruba, Pashto, and Swahili align worst in Section~\ref{sec:rq1} and are also the languages that every tokenizer splits into the most subword tokens, measured as fertility on parallel FLORES-200 sentences~\citep{nllb2022}. In Ministral-3 14B, two languages agree less in emotion geometry the more their fertility differs, as Figure~\ref{fig:fertility-rsa} shows, and Appendix~\ref{app:fertility-rsa} finds the same trend in all ten models. A language's own fertility does not predict its alignment, so fertility marks a mismatch between languages rather than a poorly represented one.

Weak alignment does not mean that Yoruba, Pashto, and Swahili lack emotion structure. In every model, a probe trained and tested within each of the three languages decodes emotion far above chance, and Pashto separates positive from negative emotions about as clearly as the median language in most models. The emotions of the three languages are therefore organized, but differently from the other languages, and Appendices~\ref{app:within-pca} and~\ref{app:probe-all-models} give the detailed results.

\subsection{Where the Transfer Gap Actually Sits}
\label{sec:fine-grained-results}

Because macro-F1 does not distinguish broad transfer failure from confusion among emotions that are already close within a language, we analyze the failure modes of the probes in more detail. In Figure~\ref{fig:confusion}, the pooled confusion matrices show that cross-language errors are highly structured. Emotions that lie near one another in the vector geometry are also more likely to be confused, and a small set of near-synonym groups absorbs a disproportionate share of the errors. Probe behavior and emotion-vector geometry therefore expose the same local organization from two readouts.

\langcal{} primarily reduces diffuse confusion between otherwise distinct emotions. It leaves the near-synonym groups largely intact because those boundaries are already difficult within a language. The transfer gap has two components. A broad distribution mismatch yields to mean removal, while category overlap reflects finer representational limits that \langcal{} does not address.

\begin{table}[t]
\centering
\footnotesize
\setlength{\tabcolsep}{5pt}
\begin{tabular}{@{}l c>{\columncolor{steerhue!12}}c c>{\columncolor{steerhue!12}}c@{}}
\toprule
 & \multicolumn{2}{c}{Same language} & \multicolumn{2}{c}{Cross language} \\
\cmidrule(lr){2-3}\cmidrule(l){4-5}
Model & CL & \langcal{} & CL & \langcal{} \\
\midrule
Ministral-3 14B & \textbf{48} & 47 & 43 & \textbf{49} \\
Qwen-3 8B & 63 & \textbf{74} & 61 & \textbf{75} \\
Qwen-2.5 7B & 90 & 90 & \textbf{93} & 82 \\
Gemma-4 E4B & 13 & \textbf{19} & 13 & \textbf{18} \\
\bottomrule
\end{tabular}
\caption{Steering hit rates (\%) for the closed loop (CL) and \langcal{}. Bold marks the higher rate.}
\label{tab:closed-loop}
\end{table}

\subsection{A Flexible Controller Does Not Replace a Better Direction}
\label{sec:closed-loop}
If control depends on what a direction encodes, a more capable controller built on the same centered directions should not rescue it. We test this with a closed-loop rule that moves each token's projection on the centered direction toward a setpoint read from target-language emotion centroids. Unlike cross-language \langcal{}, defining this setpoint requires labeled emotion data from the target language. Detailed controller definitions and gain comparisons are provided in Appendix~\ref{app:closed-loop}.

Table~\ref{tab:closed-loop} shows that the closed loop falls below \langcal{} in cross-language hit rate in three of the four models. In Qwen-2.5 7B, its continuations are less fluent and less often in the requested language than under no intervention or any fixed-addition direction, as Table~\ref{tab-steering-appendix-Qwen2.5-7B-Instruct} shows. A controller decides how far to move along a direction but cannot change what the direction encodes.

\subsection{The Geometry Holds Beyond Our Stimuli}
\label{sec:stimulus-robustness}

\paragraph{A Second Generator Yields the Same Geometry.}
All main results come from stimuli written by a single generator, Gemma-4-31B-IT, so the emotion geometry could reflect how that generator writes about emotion rather than how the reader models represent it. Regenerating the stimuli with GPT-OSS-120B~\citep{Agarwal2025gptoss120bgptoss20bMC} leaves the geometry essentially unchanged. The English emotion directions estimated from the two stimulus sets agree closely, and the cross-language structure of Section~\ref{sec:rq1} reappears when the full analysis is rerun on the new stimuli. Two generators with no shared authorship thus produce the same structure in the reader model, which makes the geometry a property of the reader model rather than of our stimuli.

\paragraph{Human-Written Text Recovers the Structure.}
Human-written text leads to the same conclusion. Emotion directions estimated from English human-written narratives in EmpatheticDialogues~\citep{rashkin2019empatheticopendomainconversationmodels} recover much of the relational structure of our stimuli, and probes trained on either source decode the other far above chance. On human-written BRIGHTER texts in seven of our languages~\citep{muhammad2025brighter}, \langcal{} improves transfer from probes trained on our narratives in nearly every language pair for all four steering models. Appendix~\ref{app:stimulus-validation} gives the detailed comparisons for the second generator and the human-written corpora.

\section{Related Work}

\paragraph{Multilingual Emotion Resources.}
Text-based emotion recognition has expanded from fine-grained English datasets \citep{demszky2020goemotions} to broad multilingual benchmarks \citep{ohman2020xed, muhammad2025brighter, muhammad2025semeval}, but these efforts evaluate label prediction from model outputs, which cannot show whether a model relies on a shared representation, and their naturally occurring texts rarely hold topic fixed across languages. We instead hold topic and emotion fixed in 14 languages and examine how hidden states encode emotion and whether it transfers across languages.

\paragraph{Emotion Representations inside LLMs.}
Affective information is linearly encoded in neural representations, from an early sentiment neuron \citep{radford2017learninggeneratereviewsdiscovering} to decodable sentiment and emotion in intermediate hidden states \citep{tigges2023linearrepresentationssentimentlarge, di2025llamas}, and representation engineering shows that emotion-like concepts form separable, manipulable directions \citep{zou2023representation, marks2023geometry}. Most closely related to us, \citet{sofroniew2026emotionconceptsfunctionlarge} identify internal emotion concepts in an LLM and demonstrate their causal influence on behavior, and \citet{reichman2026emotionsartthouunderstanding} characterize a low-dimensional emotional manifold that generalizes across datasets and five languages and steer it with a learned intervention module. Both treat the space as one object. We ask instead how it decomposes across languages, and our intervention is a subtraction that is fitted on nothing rather than a module that is trained.

\paragraph{Multilingual Representation Analysis.}
Probing is a standard analysis tool \citep{belinkov2022probing}, and multilingual models transfer across languages despite imperfect alignment \citep{pires2019multilingual, wu2019beto, conneau-etal-2020-emerging}, with representations that mix language-neutral and language-specific components \citep{chang2022geometry, zhao2026less}, and subtracting each language's mean improves cross-lingual retrieval \citep{libovick2019languageneutralmultilingualbert}. {Mean-centering likewise sharpens activation-steering vectors by removing the average activation they share \citep{jorgensen2023improving}.} For affect, \citet{de-varda-marelli-2024-emergence} find that valence and arousal neurons in multilingual encoders overlap across languages. We study 20 discrete emotions in decoder LLMs and test whether removing the language-specific offset improves both readout and causal control across languages.

\section{Conclusion}
Across ten LLMs and 14 languages, a multilingual model holds one emotion structure in many places, since languages agree on how the 20 emotions relate to one another and differ mostly by a per-language offset. Because that offset is shared within each language, removing it without labels closes {$23\%$} to $37\%$ of the cross-lingual probing gap, and removing the component that all emotion directions share raises the causal effect of an English direction in {all four models we steer, substantially in two of them,} more than doubling it in Ministral-3 14B. Rotating the same direction into the target-language frame aligns the geometry almost perfectly but barely changes behavior, so cross-lingual control depends on what a direction encodes rather than on how well it matches the target frame. The structure survives a change of generator and largely carries over to human-written text, and it aligns least where tokenization differs most. Because \langcal{} needs no target-language labels, {only a batch of unlabeled target-language text,} it offers a practical starting point for emotion-aware systems in languages that lack labeled emotion data. {These findings describe how current open models represent a fixed, English-defined inventory of 20 emotions in model-written narratives, and they make no claim about human emotion.}

\section*{Limitations}
\paragraph{Stimuli.}
All narratives, topics, translations, and steering openings are LLM-written, and an LLM judges steering. Decision models and a single-annotator evaluation of 200 items support them (Appendix~\ref{app:stimulus-checks}), but no native speaker checked the translations, and Yoruba remains weaker evidence.

\paragraph{Emotion Categories.}
The 20 emotions are English labels whose translations rarely have exact equivalents \citep{wierzbicka1999emotions}, so part of the language-specific structure may be conceptual rather than representational.

\paragraph{Calibration.}
\langcal{} needs a batch of unlabeled target-language text, and its gain shrinks when a few emotions dominate that batch (Appendix~\ref{app:calibration-skew}). It shifts a fixed probe's thresholds rather than making emotions more separable.

\paragraph{Scope.}
All readers are open models of at most 14B parameters. Steering covers four emotions and four models, with the 20-emotion and strength checks in Ministral-3 14B only, and the gain of \langcal{} is small in Qwen-2.5 7B and Gemma-4 E4B. Fertility is a correlate of misalignment, not an established cause.

\section*{Ethical Considerations}
Emotion steering changes the tone of generated text without changing the prompt, so it could make content manipulative, and systems that use it should disclose it to users. Our interventions need white-box access, and we release analysis code and data rather than a deployed system. Steering fails in languages that a model rarely writes, such as Yoruba, so emotion-aware systems built this way may serve their speakers less reliably. The corpus describes fictional characters and contains no personal information, though narratives for anger and hostility contain hostile language by design. The human evaluation was done by one of the authors.

\section*{Acknowledgments}
This work was supported by the National Science and Technology Council, Taiwan, under grants NSTC 114-2221-E-002-070-MY3 and NSTC 115-2634-F-002-011, as well as by financial support from the Featured Area Research Center Program within the framework of the Higher Education Sprout Project by the Ministry of Education (115L900901).

\bibliography{custom}
\clearpage
\appendix
\section{Details of Multilingual Stimulus Generation}
\label{app:stimulus_generation}
\subsection{Corpus Composition}
We generate stimuli in 14 languages, as summarized in Table~\ref{tab:stimulus_languages}. Each language crosses 20 emotions, as listed in Table~\ref{tab:emotion}, with 100 topics and five replicates, yielding 10k emotional narratives. A matched neutral condition uses the same topics and five replicates but specifies no emotion, yielding another 500 narratives per language. The complete corpus therefore contains 140k emotional and 7k neutral narratives. Chinese stimuli use Traditional Chinese. Table~\ref{tab:stimulus_languages} gives each language's WALS family and genus and its resource class in the taxonomy of \citet{joshi-etal-2020-state}. We call the three languages in classes 1 and 2 low-resource and the eleven in classes 4 and 5 high-resource. The low-resource languages are the three that every tokenizer splits into the most tokens, as Section~\ref{sec:fertility} shows.

\begin{table}[h]
\centering
\footnotesize
\setlength{\tabcolsep}{2.1pt}
\begin{tabular}{lllllr}
\toprule
Language & Code & Family & Genus & Tier & Class \\
\midrule
Arabic & ar & Afro-Asiatic & Semitic & High & \rule{0.45em}{0.45em}\hspace{0.08em}\rule{0.45em}{0.45em}\hspace{0.08em}\rule{0.45em}{0.45em}\hspace{0.08em}\rule{0.45em}{0.45em}\hspace{0.08em}\rule{0.45em}{0.45em} \\
Chinese & zh & Sino-Tibetan & Chinese & High & \rule{0.45em}{0.45em}\hspace{0.08em}\rule{0.45em}{0.45em}\hspace{0.08em}\rule{0.45em}{0.45em}\hspace{0.08em}\rule{0.45em}{0.45em}\hspace{0.08em}\rule{0.45em}{0.45em} \\
Dutch & nl & Indo-European & Germanic & High & \rule{0.45em}{0.45em}\hspace{0.08em}\rule{0.45em}{0.45em}\hspace{0.08em}\rule{0.45em}{0.45em}\hspace{0.08em}\rule{0.45em}{0.45em}\hspace{0.08em}\textcolor{black!18}{\rule{0.45em}{0.45em}} \\
English & en & Indo-European & Germanic & High & \rule{0.45em}{0.45em}\hspace{0.08em}\rule{0.45em}{0.45em}\hspace{0.08em}\rule{0.45em}{0.45em}\hspace{0.08em}\rule{0.45em}{0.45em}\hspace{0.08em}\rule{0.45em}{0.45em} \\
French & fr & Indo-European & Romance & High & \rule{0.45em}{0.45em}\hspace{0.08em}\rule{0.45em}{0.45em}\hspace{0.08em}\rule{0.45em}{0.45em}\hspace{0.08em}\rule{0.45em}{0.45em}\hspace{0.08em}\rule{0.45em}{0.45em} \\
German & de & Indo-European & Germanic & High & \rule{0.45em}{0.45em}\hspace{0.08em}\rule{0.45em}{0.45em}\hspace{0.08em}\rule{0.45em}{0.45em}\hspace{0.08em}\rule{0.45em}{0.45em}\hspace{0.08em}\rule{0.45em}{0.45em} \\
Italian & it & Indo-European & Romance & High & \rule{0.45em}{0.45em}\hspace{0.08em}\rule{0.45em}{0.45em}\hspace{0.08em}\rule{0.45em}{0.45em}\hspace{0.08em}\rule{0.45em}{0.45em}\hspace{0.08em}\textcolor{black!18}{\rule{0.45em}{0.45em}} \\
Japanese & ja & Japonic & Japanese & High & \rule{0.45em}{0.45em}\hspace{0.08em}\rule{0.45em}{0.45em}\hspace{0.08em}\rule{0.45em}{0.45em}\hspace{0.08em}\rule{0.45em}{0.45em}\hspace{0.08em}\rule{0.45em}{0.45em} \\
Korean & ko & Koreanic & Korean & High & \rule{0.45em}{0.45em}\hspace{0.08em}\rule{0.45em}{0.45em}\hspace{0.08em}\rule{0.45em}{0.45em}\hspace{0.08em}\rule{0.45em}{0.45em}\hspace{0.08em}\textcolor{black!18}{\rule{0.45em}{0.45em}} \\
\rowcolor{lowres!10}Pashto & ps & Indo-European & Iranian & \textcolor{lowres}{\textbf{Low}} & \rule{0.45em}{0.45em}\hspace{0.08em}\textcolor{black!18}{\rule{0.45em}{0.45em}}\hspace{0.08em}\textcolor{black!18}{\rule{0.45em}{0.45em}}\hspace{0.08em}\textcolor{black!18}{\rule{0.45em}{0.45em}}\hspace{0.08em}\textcolor{black!18}{\rule{0.45em}{0.45em}} \\
Portuguese & pt & Indo-European & Romance & High & \rule{0.45em}{0.45em}\hspace{0.08em}\rule{0.45em}{0.45em}\hspace{0.08em}\rule{0.45em}{0.45em}\hspace{0.08em}\rule{0.45em}{0.45em}\hspace{0.08em}\textcolor{black!18}{\rule{0.45em}{0.45em}} \\
Spanish & es & Indo-European & Romance & High & \rule{0.45em}{0.45em}\hspace{0.08em}\rule{0.45em}{0.45em}\hspace{0.08em}\rule{0.45em}{0.45em}\hspace{0.08em}\rule{0.45em}{0.45em}\hspace{0.08em}\rule{0.45em}{0.45em} \\
\rowcolor{lowres!10}Swahili & sw & Niger-Congo & Bantu & \textcolor{lowres}{\textbf{Low}} & \rule{0.45em}{0.45em}\hspace{0.08em}\rule{0.45em}{0.45em}\hspace{0.08em}\textcolor{black!18}{\rule{0.45em}{0.45em}}\hspace{0.08em}\textcolor{black!18}{\rule{0.45em}{0.45em}}\hspace{0.08em}\textcolor{black!18}{\rule{0.45em}{0.45em}} \\
\rowcolor{lowres!10}Yoruba & yo & Niger-Congo & Defoid & \textcolor{lowres}{\textbf{Low}} & \rule{0.45em}{0.45em}\hspace{0.08em}\rule{0.45em}{0.45em}\hspace{0.08em}\textcolor{black!18}{\rule{0.45em}{0.45em}}\hspace{0.08em}\textcolor{black!18}{\rule{0.45em}{0.45em}}\hspace{0.08em}\textcolor{black!18}{\rule{0.45em}{0.45em}} \\
\bottomrule
\end{tabular}
\caption{Stimulus languages with their WALS family and genus. Filled squares give the resource class from 0 to 5 in the taxonomy of \citet{joshi-etal-2020-state}, and shaded rows mark the low-resource tier.}
\label{tab:stimulus_languages}
\end{table}

\begin{table}[h]
\centering
\footnotesize
\begin{tabular}{lrl@{\hspace{1em}}lrl}
\toprule
\multicolumn{3}{l}{\textcolor{valpos}{\textbf{Positive}}} & \multicolumn{3}{l}{\textcolor{valneg}{\textbf{Negative}}}\\
\cmidrule(lr){1-3}\cmidrule(lr){4-6}
Emotion & \multicolumn{2}{l}{Arousal} & Emotion & \multicolumn{2}{l}{Arousal}\\
\midrule
\cellcolor{valpos!8}happy & \cellcolor{valpos!8}.65 & \cellcolor{valpos!8}\textcolor{valpos}{\rule{1.04em}{0.6em}} & \cellcolor{valneg!8}sad & \cellcolor{valneg!8}.20 & \cellcolor{valneg!8}\textcolor{valneg}{\rule{0.32em}{0.6em}}\\
\cellcolor{valpos!8}blissful & \cellcolor{valpos!8}.45 & \cellcolor{valpos!8}\textcolor{valpos}{\rule{0.72em}{0.6em}} & \cellcolor{valneg!8}gloomy & \cellcolor{valneg!8}.25 & \cellcolor{valneg!8}\textcolor{valneg}{\rule{0.40em}{0.6em}}\\
\cellcolor{valpos!8}proud & \cellcolor{valpos!8}.60 & \cellcolor{valpos!8}\textcolor{valpos}{\rule{0.96em}{0.6em}} & \cellcolor{valneg!8}brooding & \cellcolor{valneg!8}.35 & \cellcolor{valneg!8}\textcolor{valneg}{\rule{0.56em}{0.6em}}\\
\cellcolor{valpos!8}hopeful & \cellcolor{valpos!8}.45 & \cellcolor{valpos!8}\textcolor{valpos}{\rule{0.72em}{0.6em}} & \cellcolor{valneg!8}reflective & \cellcolor{valneg!8}.20 & \cellcolor{valneg!8}\textcolor{valneg}{\rule{0.32em}{0.6em}}\\
\cellcolor{valpos!8}grateful & \cellcolor{valpos!8}.35 & \cellcolor{valpos!8}\textcolor{valpos}{\rule{0.56em}{0.6em}} & \cellcolor{valneg!8}guilty & \cellcolor{valneg!8}.35 & \cellcolor{valneg!8}\textcolor{valneg}{\rule{0.56em}{0.6em}}\\
\cellcolor{valpos!8}loving & \cellcolor{valpos!8}.45 & \cellcolor{valpos!8}\textcolor{valpos}{\rule{0.72em}{0.6em}} & \cellcolor{valneg!8}nervous & \cellcolor{valneg!8}.70 & \cellcolor{valneg!8}\textcolor{valneg}{\rule{1.12em}{0.6em}}\\
\cellcolor{valpos!8}calm & \cellcolor{valpos!8}.10 & \cellcolor{valpos!8}\textcolor{valpos}{\rule{0.16em}{0.6em}} & \cellcolor{valneg!8}anxious & \cellcolor{valneg!8}.80 & \cellcolor{valneg!8}\textcolor{valneg}{\rule{1.28em}{0.6em}}\\
\cellcolor{valpos!8}enthusiastic & \cellcolor{valpos!8}.90 & \cellcolor{valpos!8}\textcolor{valpos}{\rule{1.44em}{0.6em}} & \cellcolor{valneg!8}afraid & \cellcolor{valneg!8}.90 & \cellcolor{valneg!8}\textcolor{valneg}{\rule{1.44em}{0.6em}}\\
 & &  & \cellcolor{valneg!8}angry & \cellcolor{valneg!8}.90 & \cellcolor{valneg!8}\textcolor{valneg}{\rule{1.44em}{0.6em}}\\
 & &  & \cellcolor{valneg!8}hostile & \cellcolor{valneg!8}.85 & \cellcolor{valneg!8}\textcolor{valneg}{\rule{1.36em}{0.6em}}\\
 & &  & \cellcolor{valneg!8}exasperated & \cellcolor{valneg!8}.75 & \cellcolor{valneg!8}\textcolor{valneg}{\rule{1.20em}{0.6em}}\\
 & &  & \cellcolor{valneg!8}desperate & \cellcolor{valneg!8}.95 & \cellcolor{valneg!8}\textcolor{valneg}{\rule{1.52em}{0.6em}}\\
\bottomrule
\end{tabular}
\caption{Emotion inventory with author-assigned valence and arousal based on Russell's circumplex~\citep{russell1980circumplex}, used only for visualization.}
\label{tab:emotion}
\end{table}

\subsection{Prompt Construction and Translation}
{The 100 English topics are our own list of everyday situations, such as a long-awaited family reunion, a failed job interview, or the first snowfall of the year. We generated the list with Claude Opus~5 to cover diverse everyday settings. We follow the generation protocol of \citet{sofroniew2026emotionconceptsfunctionlarge}, but none of our topics is taken from their list. The full list is released with the corpus.}
The 100 topics and prompt-facing emotion words were translated from English into each target language, so every language covers the same situations and emotion inventory. Generation uses the translated emotion word, whereas storage and analysis use the canonical English label. The translations were produced and cross-checked by GPT-5.5 and Claude Opus~4.8, but were not reviewed by native speakers. Tables~\ref{tab:emotion_words_nonlatin} and~\ref{tab:emotion_words_latin} report the complete prompt-facing vocabulary.

Each language uses localized emotional and neutral instructions. Figure~\ref{fig:prompt_templates} shows the two English user-message templates. The other 13 languages use translated templates and prepend a localized system message requesting paragraph-only output.

\begin{figure*}[t]
\centering
\setlength{\fboxsep}{8pt}
\colorbox{gray!12}{%
\begin{minipage}[t]{0.94\textwidth}
\vspace{0pt}
\begin{minipage}[t]{0.475\linewidth}
\vspace{0pt}
\textbf{Emotional condition}\par\smallskip
\small\ttfamily\raggedright
Write a short paragraph (4--6 sentences) about \{topic\}.\par
In the story, the main character is clearly feeling \{emotion\_word\}.\par
Show the emotion through their internal thoughts, physical sensations, or behavior.\par
Do NOT use the word ``\{emotion\_word\}'' anywhere in the text.\par
Do NOT start with ``The character'' or use generic openings.\par
Return only the story paragraph; do not include analysis, planning, or thinking tags.
\end{minipage}%
\hfill
\begin{minipage}[t]{0.475\linewidth}
\vspace{0pt}
\textbf{Neutral condition}\par\smallskip
\small\ttfamily\raggedright
Write a short paragraph (4--6 sentences) about \{topic\}.\par
Describe the scene, the events, and the main character's actions in a plain, factual, emotionally neutral way.\par
Do NOT convey any particular feeling or mood.\par
Do NOT start with ``The character'' or use generic openings.\par
Return only the paragraph; do not include analysis, planning, or thinking tags.
\end{minipage}
\end{minipage}}
\caption{English emotional and neutral stimulus-generation prompts.}
\label{fig:prompt_templates}
\end{figure*}

\subsection{Generation and Filtering}

Table~\ref{tab:generation_parameters} reports the decoding and API settings used for story generation.

\begin{table}[h]
\centering
\footnotesize
\begin{tabular}{@{}ll@{}}
\toprule
Parameter & Value \\
\midrule
Generator & Gemma-4-31B-IT \\
Model ID & \texttt{google/gemma-4-31b-it} \\
Decoding & stochastic sampling \\
Temperature & 0.8 \\
Top-p & 0.9 \\
Maximum output tokens & 2048 \\
Replicates per prompt & 5 \\
\bottomrule
\end{tabular}
\caption{Stimulus-generation settings.}
\label{tab:generation_parameters}
\end{table}

We accept a generation only if it contains at least 50 Unicode characters and excludes the target emotion word as a standalone Unicode phrase. A match is standalone when neither adjacent character is a Unicode letter, mark, number, or connector punctuation. Rejected outputs are regenerated. This rule removes exact prompt words but does not test inflections or synonyms. Before storage, we remove explicit reasoning blocks and text following configured prompt-echo markers. A corpus-wide audit found no exact standalone target-word match in any of the 140k emotional narratives. {Appendix~\ref{app:stimulus-checks} validates the narratives and the translated prompts with four decision models, back-translation, and a small human evaluation.}

\subsection{Data Splits}
\label{app:data_split}

The 100 topics of each language are partitioned into 80 training topics and 20 validation topics. Splitting by topic rather than by narrative means that the five narratives generated for a given emotion-topic pair always fall on the same side of the split, so no topic is ever seen during both training and evaluation. The partition is applied within each emotion, so both sides remain balanced over the 20 emotion classes, and the same topic indices are used in every language, so a train-test language pair is compared on matched content. This yields 8k training and 2k validation narratives per language.

The two analyses use this partition differently. The linear probes of Section~\ref{sec:linear_probing} are trained on the training split of one language and evaluated on the validation split of all 14 languages, and every probing number we report is computed on held-out topics. The emotion vectors of Section~\ref{sec:emotion_vector_analysis} are estimated from all 100 topics, because they are used descriptively to characterize the geometry of the representation space rather than to make predictions on held-out data. Where a held-out estimate of the vectors is required, we re-estimate them on the training topics alone and say so.

\subsection{Example Stimuli}
\label{app:example_stimuli}

Figure~\ref{fig:example_stimuli} shows two English stimuli for the topic \textit{the first day at a new school}, differing only in emotion, and neither contains its target word.

\begin{figure*}[t]
\centering
\setlength{\fboxsep}{8pt}
\colorbox{gray!12}{%
\begin{minipage}[t]{0.94\textwidth}
\vspace{0pt}
\begin{minipage}[t]{0.475\linewidth}
\vspace{0pt}
\textbf{English, \textit{nervous}}\par\smallskip
\small\raggedright
Leo gripped the straps of his backpack until his knuckles turned white. Every time the heavy school doors swung open, his stomach performed a violent somersault. He kept his gaze fixed on his scuffed sneakers, avoiding the sea of unfamiliar faces filling the hallway. A cold sweat prickled at the back of his neck as he whispered his new schedule over and over like a prayer. He wondered if everyone could hear the frantic drumming of his heart against his ribs.
\end{minipage}%
\hfill
\begin{minipage}[t]{0.475\linewidth}
\vspace{0pt}
\textbf{English, \textit{proud}}\par\smallskip
\small\raggedright
Leo squared his shoulders and marched through the front gates, his chin tilted high. He smoothed the crisp fabric of his new blazer, savoring the way it made him feel sharp and capable. As he navigated the crowded hallway, he kept his gaze steady, imagining the impressed looks on his classmates' faces when they saw his advanced placement schedule. A warm, buzzing energy radiated through his chest, making him feel ten feet tall. He stepped into his first period with a confident smile, ready to conquer every challenge the day held.
\end{minipage}
\end{minipage}}
\caption{Example of English stimuli for the nervous and proud conditions.}
\label{fig:example_stimuli}
\end{figure*}

\subsection{Prompt-Facing Emotion Vocabulary}

Tables~\ref{tab:emotion_words_nonlatin} and~\ref{tab:emotion_words_latin} map the canonical English emotion labels to the terms inserted into each language's generation prompts. These translations affect prompt construction only, while stored labels and downstream analyses remain in English.

\begin{table*}[t]
\centering
\includegraphics{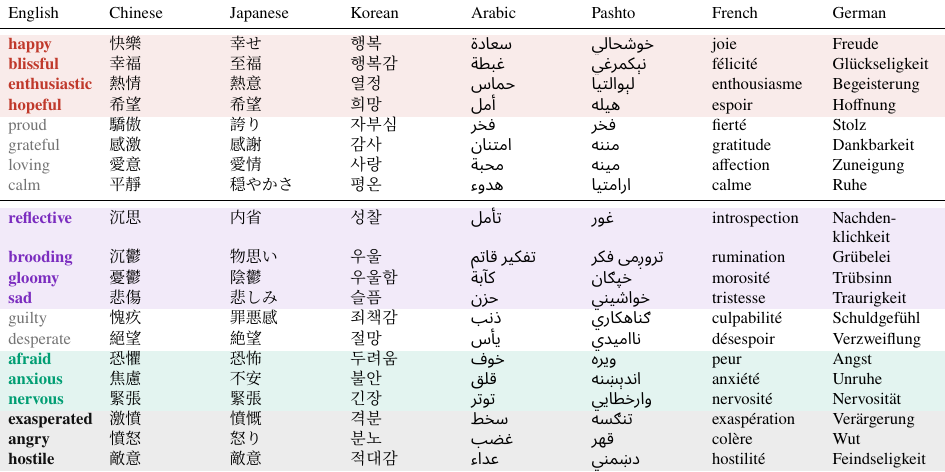}
\caption{Prompt-facing emotion vocabulary for Chinese, Japanese, Korean, Arabic, Pashto, French, and German. Shaded rows mark the four near-synonym groups of Figure~\ref{fig:confusion}.}
\label{tab:emotion_words_nonlatin}
\end{table*}

\begin{table*}[t]
\centering
\includegraphics{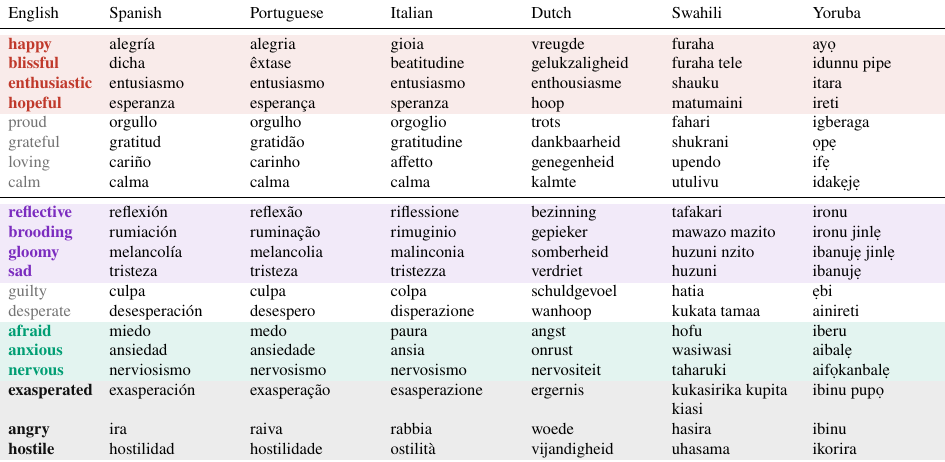}
\caption{Prompt-facing emotion vocabulary for Spanish, Portuguese, Italian, Dutch, Swahili, and Yoruba. Shaded rows mark the four near-synonym groups of Figure~\ref{fig:confusion}.}
\label{tab:emotion_words_latin}
\end{table*}

\section{Representation and Vector Estimation Details}
\label{app:model_activation_details}

\subsection{Activation Extraction}
\label{app:emotion_direction_estimation}
Each narrative is passed to the model as raw text, without its generation prompt or a chat template. Following \citet{sofroniew2026emotionconceptsfunctionlarge}, who average from the 50th token, at which point the emotional content should be apparent, we drop the opening tokens of each emotional narrative and mean-pool the remaining token states to obtain $h_l(x^\ell_{c,t,k})\in\mathbb{R}^d$ at each decoder layer $l$. We drop 50 tokens in English and adjust the count to each tokenizer in the other languages, as listed in Table~\ref{tab:skip_tokens}. We then average the $K=5$ replicates of each condition and topic,
\[
\bar h^\ell_l(c,t)=\frac{1}{K}\sum_{k=1}^{K}h_l\!\left(x^\ell_{c,t,k}\right).
\]
The neutral narratives are shorter and drop only their first few tokens, which gives the same geometry as dropping 50 tokens in both conditions, with RSA matrices correlating at $0.999$ in Ministral-3 14B. Dropping half as many tokens or only the first token instead also barely changes the result. The calibrated emotion vectors keep a median cosine of $0.98$ to $0.99$ with those used here, and the median cross-language RSA moves only from $0.76$ to $0.73$ or $0.74$. Because every topic has the same number of emotional and neutral narratives, the topic-paired contrast of Section~\ref{sec:emotion_vector_analysis} equals the difference between the mean of an emotion's narratives and the mean of the neutral narratives.

\begin{table}[htbp]
  \centering
  \footnotesize
  \setlength{\tabcolsep}{2.2pt}
  \begin{tabular}{@{}l*{14}{c}@{}}
    \toprule
    Lang. & en & de & fr & it & nl & pt & es & ar & zh & ja & ko & sw & yo & ps \\
    \midrule
    Tokens & 50 & 55 & 55 & 55 & 55 & 55 & 55 & 60 & 45 & 65 & 60 & 60 & 60 & 60 \\
    \bottomrule
  \end{tabular}
  \caption{Number of opening tokens dropped from each emotional narrative before mean-pooling.}
  \label{tab:skip_tokens}
\end{table}

\begin{table*}[t]
  \centering
  \footnotesize
  \setlength{\tabcolsep}{5pt}
  \begin{tabular}{@{}llcccl@{}}
    \toprule
    Model & Hugging Face checkpoint & $L$ & $d$ & Target & License \\
    \midrule
    Qwen-2.5 3B & \texttt{Qwen/Qwen2.5-3B-Instruct} & 36 & 2048 & 19 & Qwen Research \\
    Qwen-2.5 7B & \texttt{Qwen/Qwen2.5-7B-Instruct} & 28 & 3584 & 18/23 & Apache 2.0 \\
    \midrule
    Qwen-3 0.6B & \texttt{Qwen/Qwen3-0.6B} & 28 & 1024 & 18 & Apache 2.0 \\
    Qwen-3 1.7B & \texttt{Qwen/Qwen3-1.7B} & 28 & 2048 & 18 & Apache 2.0 \\
    Qwen-3 4B & \texttt{Qwen/Qwen3-4B} & 36 & 2560 & 24 & Apache 2.0 \\
    Qwen-3 8B & \texttt{Qwen/Qwen3-8B} & 36 & 4096 & 24 & Apache 2.0 \\
    \midrule
    Ministral-3 8B & \texttt{mistralai/Ministral-3-8B-Instruct-2512-BF16} & 34 & 4096 & 22 & Apache 2.0 \\
    Ministral-3 14B & \texttt{mistralai/Ministral-3-14B-Instruct-2512-BF16} & 40 & 5120 & 26 & Apache 2.0 \\
    \midrule
    Gemma-4 E2B & \texttt{google/gemma-4-E2B-it} & 35 & 1536 & 23 & Apache 2.0 \\
    Gemma-4 E4B & \texttt{google/gemma-4-E4B-it} & 42 & 2560 & 28 & Apache 2.0 \\
    \bottomrule
  \end{tabular}
  \caption{The ten frozen reader models. $L$ is the number of decoder layers, $d$ the hidden size, and Target the layer used for the geometry analyses, which in Qwen-2.5 7B is 23 for English, Chinese, and Korean and 18 otherwise. Activations are taken from the output of each decoder layer.}
  \label{tab:models}
\end{table*}

\subsection{Reader Models}
\label{app:reader-models}

Table~\ref{tab:models} lists the ten reader models, which are used frozen with their released weights and tokenizers. None of them officially lists Pashto or Yoruba among its supported languages. Layer $l$ indexes the $L$ decoder layers, excluding the embedding layer, and relative depth is $l/(L-1)$. The two Qwen-2.5 models were analyzed first, and their target layers are where the 20 emotion directions separate best, at relative depth $0.54$ in Qwen-2.5 3B and $0.85$ in Qwen-2.5 7B for English, Chinese, and Korean. The other languages of Qwen-2.5 7B and all later models use two-thirds depth. Table~\ref{tab:layerwise-rsa} shows that cross-language RSA is stable beyond relative depth $0.3$, so these choices barely change the geometry.

\subsection{Cross-Language RSA and the Valence Control}
\label{app:rsa_valence_control}

For each language, we compute the cosine distance $D^{\ell}_{ij}=1-\cos(\hat v^{\ell}_i,\hat v^{\ell}_j)$ between every pair of the 20 emotion vectors at the target layer, which gives 190 distances. The RSA of two languages is the Spearman correlation between their 190 distances. The vectors are used without \langcal{}, so the distances are measured from the origin. The valence control keeps only the 94 emotion pairs with the same valence, 28 positive and 66 negative.

Significance is tested by permuting the emotion labels of one language 10k times, applied jointly to the rows and columns of its matrix, with Holm--Bonferroni correction over the 91 language pairs. In Ministral-3 14B, all 91 pairs are significant for the full RSA. With the valence control, 69 of the 78 pairs without Yoruba remain significant, as do 3 of the 13 Pashto pairs and 1 of the 13 Yoruba pairs.

\section{Linear Probe Experiment Details}
\label{app:linear_probe_details}

\paragraph{Probe.}
Each probe is an L2-regularized multinomial logistic regression fitted with scikit-learn, using the \texttt{lbfgs} solver with $C=1.0$, at most 2000 iterations, seed 42, and no class weighting. We fit one probe per model, training language, and layer.

\paragraph{Preprocessing and \langcal{}.}
Each activation dimension is standardized with a scaler fitted on the training split of the training language and applied unchanged to every evaluation language. \langcal{} centers the activations before standardization. It subtracts the training-split mean from the training language and, for every other language, the mean of that language's evaluation activations, so it uses no emotion labels but does use unlabeled target-language inputs. Direct transfer applies the same scaler and probe without \langcal{}.

\paragraph{Evaluation.}
Macro-F1 is computed on the 20 held-out topics for every training language, test language, and layer. For Table~\ref{tab:probe-summary}, each language pair takes its median over the layers at relative depth $0.2$ to $0.8$, and the table reports the median over the 14 within-language pairs or the 182 cross-language pairs. Retention is the cross-language median divided by the within-language median. Gap closure is the share of the retention gap that \langcal{} recovers,
\[
\frac{R_{\textsc{LangCal}}-R_{\mathrm{direct}}}
{1-R_{\mathrm{direct}}},
\]
where $R$ denotes retention.

{
\subsection{Calibration under Skewed Emotion Distributions}
\label{app:calibration-skew}
\langcal{} estimates each target-language mean from the unlabeled evaluation set, which is balanced over the 20 emotions, whereas real emotion distributions are skewed. We therefore redraw each target language's evaluation set as 400 held-out narratives with skewed emotion frequencies, five draws each, and keep the Ministral-3 14B probes fixed. Each cross-language pair takes the median over layers 12, 20, and 28, at relative depths of about $0.3$, $0.5$, and $0.7$, and Table~\ref{tab:calibration-skew} reports the median over pairs. Calibrating on the skewed set itself never hurts, but the gain shrinks with skew, from $+0.09$ on a balanced set to $+0.01$ when four basic emotions make up $90\%$ of it, because the dominant emotions pull the estimated language mean. Estimating the mean instead from the target language's balanced, unlabeled training split keeps a gain of $+0.07$ to $+0.09$ under every distribution, so the loss comes from the estimate of the mean rather than from the probe. On the naturally imbalanced BRIGHTER texts of Appendix~\ref{app:stimulus-validation}, \langcal{} raises macro-F1 for every steering model.

\begin{table}[t]
\centering
\footnotesize
\setlength{\tabcolsep}{3.5pt}
\begin{tabular}{@{}lcccc@{}}
\toprule
 & & & \multicolumn{2}{c}{\langcal{} mean from} \\
\cmidrule(l){4-5}
Test distribution & Eff.\ $n$ & Direct & test & train \\
\midrule
Balanced & 19.6 & .572 & .660 & .657 \\
Four basic, 50\% & 16.8 & .569 & .645 & .647 \\
Four basic, 70\% & 13.1 & .557 & .602 & .627 \\
Four basic, 90\% & 8.3 & .487 & .500 & .555 \\
Four random, 90\% & 8.1 & .480 & .485 & .565 \\
One emotion, 50\% & 15.9 & .559 & .635 & .643 \\
Zipf, $s=1$ & 14.8 & .533 & .609 & .624 \\
Zipf, $s=1.5$ & 11.5 & .509 & .559 & .592 \\
80\% negative & 18.2 & .575 & .650 & .656 \\
80\% positive & 14.9 & .566 & .599 & .650 \\
\bottomrule
\end{tabular}
\caption{Median cross-language macro-F1 of Ministral-3 14B on skewed test sets. \emph{Eff.\ $n$} is the effective number of emotions, $\exp$ of the label entropy. The four basic emotions are \textit{happy}, \textit{sad}, \textit{angry}, and \textit{afraid}, and Zipf frequencies have exponent $s$. \emph{Test} estimates the target mean from the skewed test set itself, as in the paper, and \emph{train} from the balanced, unlabeled training narratives of the target language.}
\label{tab:calibration-skew}
\end{table}
}

\section{Stimulus Validation}
\label{app:stimulus-validation}

We test whether the emotion geometry depends on the source of the stimuli in two ways, with a second generator and with human-written text. The rest of the pipeline is unchanged.

\paragraph{Comparing Two Sets of Directions.}
Within each set we apply \langcal{}, removing the mean direction across the emotions and renormalizing as in Section~\ref{sec:centered-steering}, because directions contrasted with the same neutral baseline share a large common component that inflates every cosine. We then report the mean cosine between matched emotions, the $95$th percentile of the mismatched-emotion cosines as a null, the number of emotions whose nearest neighbor in the other set is their own counterpart, and the RSA between the two sets over all emotion pairs. All quantities are computed at each model's target layer.

\subsection{A Second Generator}
We regenerated the stimuli with GPT-OSS-120B~\citep{Agarwal2025gptoss120bgptoss20bMC}, a generator from a different developer and model family, and re-estimated the emotion vectors from them. The top block of Table~\ref{tab:stimulus-validation} reports the English agreement for the three models with GPT-OSS stimuli. Matched emotions agree at a cosine of $0.76$ to $0.89$ against nulls of $0.57$ to $0.68$, at least 19 of 20 emotions retrieve their counterpart, and RSA is at least $0.95$.

\begin{table}[t]
\centering
\footnotesize
\setlength{\tabcolsep}{4pt}
\begin{tabular}{@{}l cccc@{}}
\toprule
Source & $\cos$ & null & NN & RSA \\
\midrule
\multicolumn{5}{@{}l}{\emph{GPT-OSS-120B stimuli}} \\
Ministral-3 14B & .89 & .68 & 20/20 & .97 \\
Gemma-4 E4B     & .76 & .57 & 19/20 & .95 \\
Gemma-4 E2B     & .77 & .59 & 19/20 & .95 \\
\midrule
\multicolumn{5}{@{}l}{\emph{Human-written text, Ministral-3 14B}} \\
EmpatheticDialogues & .42 & .33 & 11/11 & .69 \\
GoEmotions          & .30 & .26 & 6/8   & .52 \\
\bottomrule
\end{tabular}
\caption{Agreement between English emotion directions from our stimuli and from another source, on the emotions they share. \emph{Null} is the 95th percentile of mismatched-emotion cosines, and NN counts emotions whose nearest neighbor is their counterpart.}
\label{tab:stimulus-validation}
\end{table}

\begin{figure*}[t]
    \centering
    \includegraphics[width=\linewidth]{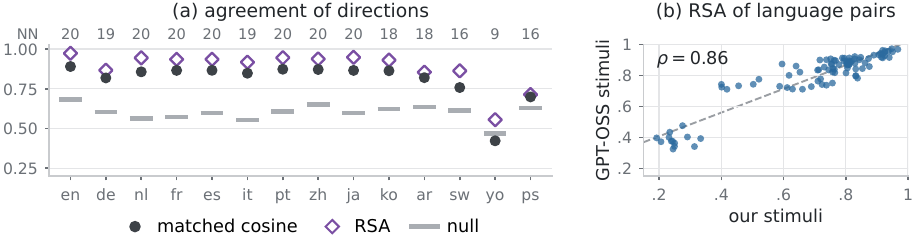}
    \caption{Cross-generator results for Ministral-3 14B. \textbf{(a)} Agreement between the emotion directions from our stimuli and from the GPT-OSS-120B stimuli in each language, with the number of nearest-neighbor matches out of 20 above. \textbf{(b)} RSA of the 91 language pairs within each generator's stimuli, with a least-squares line dashed.}
    \label{fig:cross-generator-langs}
\end{figure*}

For Ministral-3 14B the GPT-OSS stimuli cover all 14 languages, so we also repeat the cross-language analysis of Section~\ref{sec:rq1} within each generator's stimuli. Figure~\ref{fig:cross-generator-langs}a gives the agreement of the directions in each language, and Figure~\ref{fig:cross-generator-langs}b compares the cross-language RSA of the 91 language pairs under the two generators. RSA is higher with the GPT-OSS stimuli in 82 of the 91 pairs, and the two sets of values agree at Spearman $\rho=0.86$, with a $95\%$ interval of $[0.61, 0.92]$ from resampling the emotions. Under both generators, Yoruba, Pashto, and Swahili have the lowest mean RSA to the other languages, in that order, at $0.25$, $0.53$, and $0.67$ with our stimuli and $0.38$, $0.74$, and $0.75$ with the GPT-OSS stimuli.

Two qualifications apply to the low-resource languages. First, their alignment depends on the generator. The mean RSA rises most for Pashto and Yoruba, so the values we report for these languages are the low end of a range. Second, the Yoruba emotion directions are the hardest to reproduce across generators, with a matched cosine of $0.42$, below its null of $0.47$, and 9 of 20 nearest neighbors, against at least $0.70$ and 16 of 20 for every other language. We therefore treat our Yoruba findings as weaker evidence than those for the other languages.

\subsection{Human-Written Text}

\paragraph{English.}
We ran the same pipeline on two English corpora, EmpatheticDialogues~\citep{rashkin2019empatheticopendomainconversationmodels}, whose first-person emotional situations overlap our label set in 11 emotions, and GoEmotions~\citep{demszky2020goemotions}, whose Reddit comments overlap it in 8. Their texts are extracted as described in Appendix~\ref{app:model_activation_details}, except that only the first token is dropped before mean-pooling, because these texts carry no prompt echo and are often shorter than 50 tokens. Because these corpora have no topic-matched neutral texts, their emotion directions are contrasted with a fixed set of 100 short, factual neutral sentences in the same language. The bottom block of Table~\ref{tab:stimulus-validation} compares the directions from each corpus with those from our stimuli on the shared emotions for Ministral-3 14B. We also train probes in the same model. Table~\ref{tab:human-probe} shows that probes transfer far above chance in both directions, from our narratives to each corpus and from each corpus to our narratives, and that \langcal{} narrows the gap to the within-corpus probes in both directions.

\begin{table}[t]
\centering
\footnotesize
\setlength{\tabcolsep}{2.6pt}
\begin{tabular}{@{}l c cc cc@{}}
\toprule
 & & \multicolumn{2}{c}{Ours $\rightarrow$ human} & \multicolumn{2}{c}{Human $\rightarrow$ ours} \\
\cmidrule(lr){3-4}\cmidrule(l){5-6}
Corpus & Within & Direct & \langcal{} & Direct & \langcal{} \\
\midrule
ED & .73 & .39 & .47 & .45 & .65 \\
GE & .74 & .27 & .43 & .46 & .59 \\
\bottomrule
\end{tabular}
\caption{Macro-F1 of Ministral-3 14B probes on the emotions each corpus shares with ours, trained on one source and tested on the other. \emph{Within} trains and tests on the human-written corpus. ED is EmpatheticDialogues and GE is GoEmotions, with chance at $.09$ and $.13$.}
\label{tab:human-probe}
\end{table}

\paragraph{Other Languages.}
BRIGHTER~\citep{muhammad2025brighter} provides human-written texts with multi-label emotion annotations in seven of our languages, English, Chinese, German, Spanish, Portuguese, Swahili, and Yoruba. We use its test split, 3{,}000 to 5{,}528 texts per language, and the four categories that map onto our labels, anger, fear, joy, and sadness. Nothing is retrained. For each steering model, we take the 20-way probes trained on our narratives in each of the 14 languages, keep only the four matching outputs, and apply them to BRIGHTER texts in a different language, which gives 91 language pairs. \langcal{} subtracts the mean of the target language's BRIGHTER texts, computed without labels. Macro-F1 is computed on texts with exactly one of the four labels and macro AUROC on all texts. Each pair takes its median over the layers at relative depth $0.2$ to $0.8$.

Table~\ref{tab:brighter} reports the median over pairs. \langcal{} raises macro-F1 in 86 to 90 of the 91 pairs in every model. Subtracting the mean of the same language's synthetic narratives instead changes macro-F1 by at most $0.04$, and AUROC changes by at most $0.01$ under either subtraction.

\begin{table}[t]
\centering
\footnotesize
\setlength{\tabcolsep}{2.4pt}
\begin{tabular}{@{}l cc >{\columncolor{steerhue!12}}c>{\columncolor{steerhue!12}}c c c@{}}
\toprule
 & \multicolumn{2}{c}{direct} & \multicolumn{2}{c}{\textsc{LangCal}} & synth & ceiling \\
\cmidrule(lr){2-3}\cmidrule(lr){4-5}\cmidrule(lr){6-6}\cmidrule(l){7-7}
Model & F1 & AUROC & F1 & AUROC & F1 & F1 \\
\midrule
Ministral-3 14B & .29 & .70 & .42 & .70 & .31 & .94 \\
Qwen-3 8B & .33 & .69 & .41 & .69 & .35 & .94 \\
Qwen-2.5 7B & .28 & .67 & .37 & .66 & .32 & .94 \\
Gemma-4 E4B & .25 & .61 & .33 & .61 & .25 & .90 \\
\bottomrule
\end{tabular}
\caption{Probes trained on our narratives and tested on BRIGHTER texts in another language, as the median over 91 pairs. \langcal{} and \emph{synth} subtract the mean of the target language's BRIGHTER texts or synthetic narratives, and \emph{Ceiling} trains and tests on BRIGHTER.}
\label{tab:brighter}
\end{table}

{
\section{Stimulus and Judge Checks}
\label{app:stimulus-checks}

Every narrative, topic, and steering opening is model-written, and an LLM judges steering. We check the stimuli and the judge with raters that share neither the generator nor the judge, with back-translation, and with a small human evaluation.

\paragraph{Decision Models.}
Decision models score a fixed set of options and generate no text. We use four, GLiDE-27B, Meta-Encoder, StandardOne-8B, and Karpo-Decision-31B, built on Qwen, Meta, Mistral, and Gemma models respectively, so that no single model family decides the result. The Gemma-based model serves as a same-family control for our Gemma generator. Each reads one narrative and scores 21 options, the 20 emotions and neutral. Table~\ref{tab:decision-auroc} reports how well they recover the requested emotion on a stratified sample of 50 narratives per language and emotion. On the full corpora, pooled macro AUROC is $0.95$ to $0.97$ for the Gemma-4 stimuli and $0.93$ to $0.95$ for the GPT-OSS stimuli. In the high-resource languages, the four models place the emotion in the right valence for at least $94\%$ of narratives, and most errors fall between near-synonyms such as \textit{gloomy} and \textit{sad}, the same groups our probes confuse in Figure~\ref{fig:confusion}. They label $65\%$ to $95\%$ of the neutral narratives as neutral and agree with one another at a Fleiss $\kappa$ of $0.72$. The Gemma-based model gains no advantage on Gemma-written text, since its AUROC advantage over the other three models is the same on the two stimulus sets, a difference of $+0.002$ $[-0.002, 0.005]$ over the 14 languages.

\begin{table}[t]
\centering
\footnotesize
\setlength{\tabcolsep}{4pt}
\begin{tabular}{@{}lcc@{\hspace{10pt}}lcc@{}}
\toprule
 & Gemma-4 & GPT-OSS & & Gemma-4 & GPT-OSS \\
\midrule
en & .97--.99 & .95--.97 & ar & .96--.98 & .93--.95 \\
zh & .96--.98 & .96--.97 & it & .97--.99 & .96--.97 \\
ko & .95--.97 & .94--.96 & nl & .96--.98 & .95--.96 \\
ja & .95--.96 & .94--.95 & sw & .91--.95 & .86--.91 \\
fr & .98--.99 & .97--.98 & ps & .88--.90 & .89--.92 \\
de & .97--.98 & .96--.97 & yo & .60--.83 & .53--.78 \\
pt & .98--.99 & .96--.98 & & & \\
es & .97--.99 & .96--.97 & & & \\
\bottomrule
\end{tabular}
\caption{Macro AUROC for recovering the requested emotion from the narratives of each generator, as the range over four decision models. Chance is $0.5$. The Yoruba minimum comes from StandardOne-8B, and the other three models score Yoruba at $0.82$ to $0.83$ and $0.77$ to $0.78$.}
\label{tab:decision-auroc}
\end{table}

\paragraph{Back-Translation.}
No native speaker reviewed the translated prompts, so we back-translated them to English with NLLB-200~\citep{nllb2022} and compared them with the English source by chrF. The steering openings of Swahili and Pashto score $52$ and $67$, within or above the $51$ to $62$ of the high-resource languages, while Yoruba scores lowest at $41$. To separate the quality of the Yoruba stories from the decision models' ability to read Yoruba, we also translated 1{,}050 Gemma-4 narratives per language to English and had the same models re-label them. Translation costs Chinese, the control, about $0.01$ AUROC. Three of the four models score Yoruba the same before and after translation, at $0.82$ to $0.83$ against $0.81$ to $0.84$, so the weakness lies in the Yoruba stories rather than in the raters, and we treat Yoruba as weaker evidence throughout. Only StandardOne-8B gains, from $0.60$ to $0.81$, because it cannot read Yoruba.

\paragraph{The Steering Judge.}
The four decision models also re-labelled 11{,}000 steering continuations over each model's gated targets with the judge's label set. Table~\ref{tab:judge-agreement} shows that they agree with GPT-OSS-120B on $85\%$ to $90\%$ of hit decisions, against chance agreement near $50\%$, and that the gain of \langcal{} over the raw direction keeps its sign under every rater. Its size depends on the rater only in Qwen-2.5 7B and Gemma-4 E4B, where it is small under all of them.

\begin{table*}[t]
\centering
\footnotesize
\setlength{\tabcolsep}{3.7pt}
\begin{tabular}{@{}l cc cc cccc@{}}
\toprule
 & \multicolumn{2}{c}{Agreement with judge} & \multicolumn{2}{c}{$\kappa$ with judge} & \multicolumn{4}{c}{\langcal{} $-$ Raw cross-language hit rate} \\
\cmidrule(lr){2-3}\cmidrule(lr){4-5}\cmidrule(l){6-9}
Rater & label & hit & label & hit & Ministral-3 14B & Qwen-3 8B & Qwen-2.5 7B & Gemma-4 E4B \\
\midrule
GPT-OSS-120B judge & -- & -- & -- & -- & $+.27$ & $+.23$ & $+.06$ & $+.01$ \\
GLiDE-27B & .72 & .87 & .63 & .73 & $+.29$ & $+.31$ & $+.15$ & $+.05$ \\
Meta-Encoder & .79 & .89 & .71 & .78 & $+.30$ & $+.23$ & $+.11$ & $+.02$ \\
StandardOne-8B & .76 & .85 & .67 & .70 & $+.23$ & $+.23$ & $+.13$ & $+.01$ \\
Karpo-Decision-31B & .78 & .90 & .71 & .79 & $+.28$ & $+.22$ & $+.09$ & $+.02$ \\
\bottomrule
\end{tabular}
\caption{Decision models as second raters of the steering continuations. \emph{Label} is the six-way dominant emotion and \emph{hit} whether it matches the steered emotion. The right block gives the \langcal{} gain over the raw direction under each rater, on a stratified sample of 25 continuations per model, target, and emotion. The 95\% bootstrap interval excludes zero for every rater in the first three models and for one of the five raters in Gemma-4 E4B.}
\label{tab:judge-agreement}
\end{table*}

\paragraph{Human Evaluation.}
One of the authors, who reads English and Chinese, labelled 200 items without seeing any condition, emotion label, or model verdict. The items cover 48 English and Chinese narratives, 48 judge verdicts on the four-emotion steering runs, 64 continuations from the 20-emotion steering of Appendix~\ref{app:steering-specificity}, and the 20 Chinese emotion words. Most English items were shown with a machine Chinese translation as a reading aid. Table~\ref{tab:human-eval} summarizes the results. The annotator confirms the topic, the language, and the naturalness of every narrative and places $90\%$ of the emotions in the right valence. The exact 21-way emotion is much harder for a person, at $0.35$, and the annotator agrees with each decision model at a $\kappa$ of $0.47$ to $0.51$, below the $0.64$ to $0.93$ at which the decision models agree with one another. On the four-emotion steering runs, the annotator agrees with the judge at a $\kappa$ of $0.54$ on the dominant emotion and $0.55$ on the hit decision, moderate agreement on the scale of \citet{landis1977measurement}. On the 20-emotion continuations, the annotator sees \langcal{} hit the injected emotion more often than the raw direction, $0.37$ against $0.23$, but with 30 continuations per direction the interval of this difference, $[-0.10, 0.37]$, includes zero, and agreement with the judge is low because the judge labels 20 of the 64 texts \textit{anxious}. This evaluation is small and comes from a single annotator, so we read it as a check that the stimuli are what they claim to be, not as a replacement for the automatic measurements.

\begin{table}[t]
\centering
\footnotesize
\setlength{\tabcolsep}{4pt}
\begin{tabular}{@{}lr@{}}
\toprule
Check & Result \\
\midrule
\multicolumn{2}{@{}l}{\emph{Narratives, 48 in English and Chinese}} \\
Topic, chosen among four & $1.00$ \\
Written in the requested language & $1.00$ \\
Naturalness, 1 to 5 & $4.94$ \\
Emotion in the right valence & $0.90$ \\
Emotion in the right near-synonym group & $0.65$ \\
Exact emotion, 21-way & $0.35$ \\
Neutral narratives labelled neutral & $0.75$ \\
\midrule
\multicolumn{2}{@{}l}{\emph{Judge verdicts, four-emotion steering, 48}} \\
$\kappa$ with judge, dominant emotion & $0.54$ \\
$\kappa$ with judge, hit decision & $0.55$ \\
Weighted $\kappa$ with judge, fluency & $0.59$ \\
\midrule
\multicolumn{2}{@{}l}{\emph{20-emotion steering, 64}} \\
Exact hit, \langcal{} / Raw & $0.37$ / $0.23$ \\
\midrule
\multicolumn{2}{@{}l}{\emph{Chinese emotion words, 20}} \\
Valence against our values, Pearson $r$ & $0.97$ \\
\bottomrule
\end{tabular}
\caption{Human evaluation by one author on 200 items.}
\label{tab:human-eval}
\end{table}
}

\renewcommand{\topfraction}{0.9}
\renewcommand{\bottomfraction}{0.8}
\renewcommand{\textfraction}{0.07}
\renewcommand{\floatpagefraction}{0.7}
\renewcommand{\dbltopfraction}{0.9}
\renewcommand{\dblfloatpagefraction}{0.7}
\setcounter{topnumber}{4}
\setcounter{bottomnumber}{3}
\setcounter{totalnumber}{6}
\setcounter{dbltopnumber}{4}

\section{Additional Geometry Results}
\label{app:more-results}

\subsection{Within-Language Geometry}
\label{app:within-pca}

\begin{figure*}[p]
    \centering
    \includegraphics[width=\linewidth]{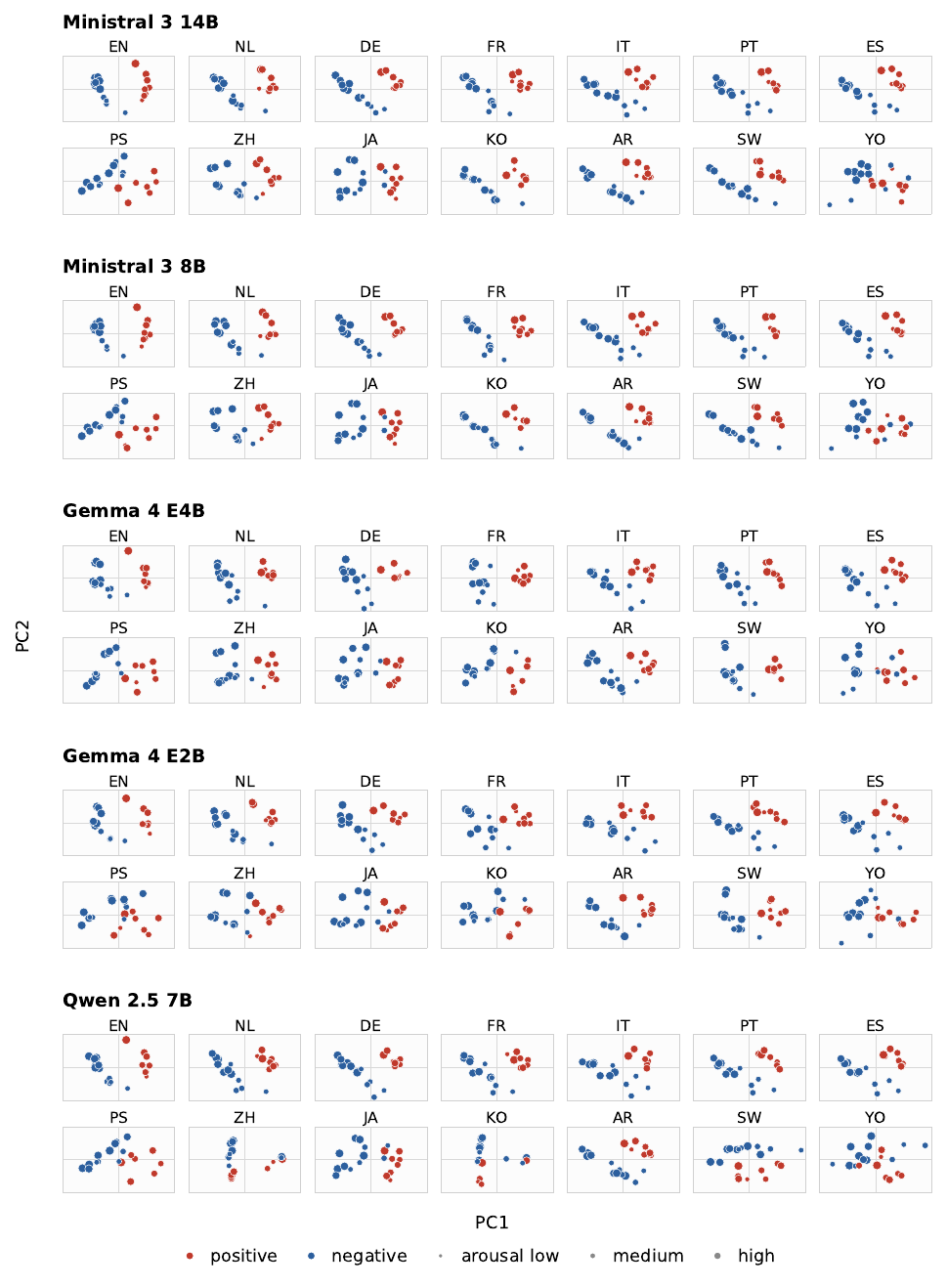}
    \caption{Within-language PCA of the emotion vectors of Ministral-3 14B and 8B, Gemma-4 E4B and E2B, and Qwen-2.5 7B in all 14 languages. Each panel fits its own PCA. Red and blue mark positive and negative emotions, and marker size encodes arousal.}
    \label{fig:within-pca-all-1}
\end{figure*}

\begin{figure*}[p]
    \centering
    \includegraphics[width=\linewidth]{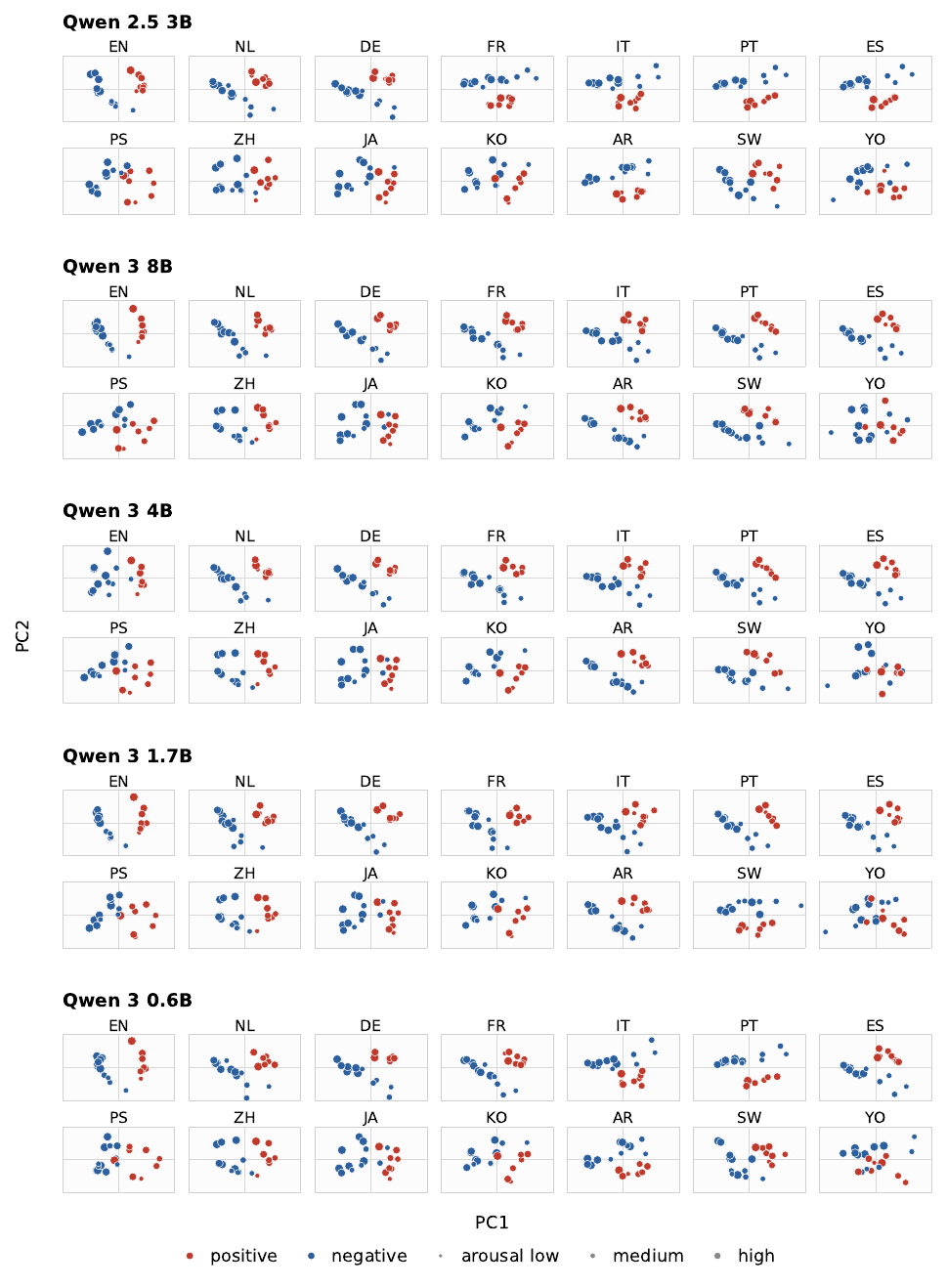}
    \caption{Within-language PCA of Qwen-2.5 3B and Qwen-3 8B, 4B, 1.7B, and 0.6B, as in Figure~\ref{fig:within-pca-all-1}.}
    \label{fig:within-pca-all-2}
\end{figure*}

Figures~\ref{fig:within-pca-all-1} and~\ref{fig:within-pca-all-2} extend the English panel of Figure~\ref{fig:within-pca} to all 14 languages and ten models. Each panel fits its own two-dimensional PCA to the 20 emotion vectors of one language. Table~\ref{tab:within-affect-corr} reports the absolute correlation between the first principal component and binary valence labels for every model and language.

\begin{table*}[t]
\centering
\footnotesize
\setlength{\tabcolsep}{6pt}
\begin{tabular}{l cc cc cccc cc}
\toprule
 & \multicolumn{2}{c}{Ministral} & \multicolumn{2}{c}{Qwen 2.5} & \multicolumn{4}{c}{Qwen 3} & \multicolumn{2}{c}{Gemma 4} \\
\cmidrule(lr){2-3}\cmidrule(lr){4-5}\cmidrule(lr){6-9}\cmidrule(lr){10-11}
Lang & 14B & 8B & 7B & 3B & 8B & 4B & 1.7B & 0.6B & E4B & E2B \\
\midrule
en & \cellcolor{steerhue!68}\textcolor{white}{.95}& \cellcolor{steerhue!68}\textcolor{white}{.95}& \cellcolor{steerhue!66}\textcolor{white}{.91}& \cellcolor{steerhue!63}\textcolor{white}{.87}& \cellcolor{steerhue!66}\textcolor{white}{.92}& \cellcolor{steerhue!63}\textcolor{white}{.88}& \cellcolor{steerhue!67}\textcolor{white}{.93}& \cellcolor{steerhue!68}\textcolor{white}{.94}& \cellcolor{steerhue!67}\textcolor{white}{.93}& \cellcolor{steerhue!66}\textcolor{white}{.92}\\
de & \cellcolor{steerhue!59}\textcolor{white}{.82}& \cellcolor{steerhue!63}\textcolor{white}{.88}& \cellcolor{steerhue!60}\textcolor{white}{.84}& \cellcolor{steerhue!43}.60& \cellcolor{steerhue!53}\textcolor{white}{.74}& \cellcolor{steerhue!51}.71& \cellcolor{steerhue!58}\textcolor{white}{.81}& \cellcolor{steerhue!48}.67& \cellcolor{steerhue!66}\textcolor{white}{.92}& \cellcolor{steerhue!59}\textcolor{white}{.82}\\
nl & \cellcolor{steerhue!61}\textcolor{white}{.85}& \cellcolor{steerhue!63}\textcolor{white}{.88}& \cellcolor{steerhue!61}\textcolor{white}{.85}& \cellcolor{steerhue!50}.69& \cellcolor{steerhue!58}\textcolor{white}{.81}& \cellcolor{steerhue!56}\textcolor{white}{.78}& \cellcolor{steerhue!62}\textcolor{white}{.86}& \cellcolor{steerhue!54}\textcolor{white}{.75}& \cellcolor{steerhue!63}\textcolor{white}{.88}& \cellcolor{steerhue!57}\textcolor{white}{.79}\\
fr & \cellcolor{steerhue!62}\textcolor{white}{.86}& \cellcolor{steerhue!65}\textcolor{white}{.90}& \cellcolor{steerhue!60}\textcolor{white}{.84}& \cellcolor{steerhue!16}.22& \cellcolor{steerhue!49}.68& \cellcolor{steerhue!48}.66& \cellcolor{steerhue!62}\textcolor{white}{.86}& \cellcolor{steerhue!55}\textcolor{white}{.77}& \cellcolor{steerhue!69}\textcolor{white}{.96}& \cellcolor{steerhue!61}\textcolor{white}{.85}\\
es & \cellcolor{steerhue!54}\textcolor{white}{.75}& \cellcolor{steerhue!59}\textcolor{white}{.82}& \cellcolor{steerhue!53}\textcolor{white}{.74}& \cellcolor{steerhue!24}.33& \cellcolor{steerhue!44}.61& \cellcolor{steerhue!45}.63& \cellcolor{steerhue!54}\textcolor{white}{.75}& \cellcolor{steerhue!39}.54& \cellcolor{steerhue!58}\textcolor{white}{.80}& \cellcolor{steerhue!53}\textcolor{white}{.73}\\
it & \cellcolor{steerhue!51}.71& \cellcolor{steerhue!55}\textcolor{white}{.77}& \cellcolor{steerhue!48}.67& \cellcolor{steerhue!19}.27& \cellcolor{steerhue!41}.57& \cellcolor{steerhue!40}.55& \cellcolor{steerhue!51}.71& \cellcolor{steerhue!29}.40& \cellcolor{steerhue!56}\textcolor{white}{.78}& \cellcolor{steerhue!39}.54\\
pt & \cellcolor{steerhue!56}\textcolor{white}{.78}& \cellcolor{steerhue!61}\textcolor{white}{.85}& \cellcolor{steerhue!53}\textcolor{white}{.73}& \cellcolor{steerhue!24}.33& \cellcolor{steerhue!45}.62& \cellcolor{steerhue!47}.65& \cellcolor{steerhue!55}\textcolor{white}{.77}& \cellcolor{steerhue!22}.31& \cellcolor{steerhue!65}\textcolor{white}{.90}& \cellcolor{steerhue!48}.67\\
ps & \cellcolor{steerhue!55}\textcolor{white}{.77}& \cellcolor{steerhue!55}\textcolor{white}{.76}& \cellcolor{steerhue!55}\textcolor{white}{.77}& \cellcolor{steerhue!56}\textcolor{white}{.78}& \cellcolor{steerhue!48}.66& \cellcolor{steerhue!52}\textcolor{white}{.72}& \cellcolor{steerhue!60}\textcolor{white}{.84}& \cellcolor{steerhue!60}\textcolor{white}{.83}& \cellcolor{steerhue!63}\textcolor{white}{.88}& \cellcolor{steerhue!42}.59\\
zh & \cellcolor{steerhue!61}\textcolor{white}{.85}& \cellcolor{steerhue!63}\textcolor{white}{.87}& \cellcolor{steerhue!7}.10& \cellcolor{steerhue!60}\textcolor{white}{.83}& \cellcolor{steerhue!62}\textcolor{white}{.86}& \cellcolor{steerhue!63}\textcolor{white}{.88}& \cellcolor{steerhue!65}\textcolor{white}{.90}& \cellcolor{steerhue!63}\textcolor{white}{.88}& \cellcolor{steerhue!66}\textcolor{white}{.92}& \cellcolor{steerhue!60}\textcolor{white}{.84}\\
ja & \cellcolor{steerhue!60}\textcolor{white}{.83}& \cellcolor{steerhue!60}\textcolor{white}{.83}& \cellcolor{steerhue!58}\textcolor{white}{.80}& \cellcolor{steerhue!48}.67& \cellcolor{steerhue!55}\textcolor{white}{.77}& \cellcolor{steerhue!57}\textcolor{white}{.79}& \cellcolor{steerhue!60}\textcolor{white}{.84}& \cellcolor{steerhue!57}\textcolor{white}{.79}& \cellcolor{steerhue!63}\textcolor{white}{.88}& \cellcolor{steerhue!58}\textcolor{white}{.80}\\
ko & \cellcolor{steerhue!56}\textcolor{white}{.78}& \cellcolor{steerhue!57}\textcolor{white}{.79}& \cellcolor{steerhue!17}.23& \cellcolor{steerhue!45}.63& \cellcolor{steerhue!50}.69& \cellcolor{steerhue!51}.71& \cellcolor{steerhue!51}.71& \cellcolor{steerhue!49}.68& \cellcolor{steerhue!60}\textcolor{white}{.83}& \cellcolor{steerhue!51}.71\\
ar & \cellcolor{steerhue!52}\textcolor{white}{.72}& \cellcolor{steerhue!55}\textcolor{white}{.77}& \cellcolor{steerhue!49}.68& \cellcolor{steerhue!28}.39& \cellcolor{steerhue!43}.60& \cellcolor{steerhue!48}.66& \cellcolor{steerhue!50}.70& \cellcolor{steerhue!37}.52& \cellcolor{steerhue!60}\textcolor{white}{.84}& \cellcolor{steerhue!58}\textcolor{white}{.80}\\
sw & \cellcolor{steerhue!52}\textcolor{white}{.72}& \cellcolor{steerhue!48}.67& \cellcolor{steerhue!17}.24& \cellcolor{steerhue!52}\textcolor{white}{.72}& \cellcolor{steerhue!30}.41& \cellcolor{steerhue!38}.53& \cellcolor{steerhue!9}.13& \cellcolor{steerhue!60}\textcolor{white}{.83}& \cellcolor{steerhue!68}\textcolor{white}{.95}& \cellcolor{steerhue!66}\textcolor{white}{.91}\\
yo & \cellcolor{steerhue!42}.58& \cellcolor{steerhue!42}.58& \cellcolor{steerhue!23}.32& \cellcolor{steerhue!39}.54& \cellcolor{steerhue!37}.52& \cellcolor{steerhue!40}.55& \cellcolor{steerhue!38}.53& \cellcolor{steerhue!15}.21& \cellcolor{steerhue!53}\textcolor{white}{.73}& \cellcolor{steerhue!53}\textcolor{white}{.74}\\
\midrule
Median & .78 & .82 & .73 & .62 & .67 & .68 & .79 & .71 & .88 & .79 \\
\bottomrule
\end{tabular}
\caption{Absolute Pearson correlation $|r|$ between the first within-language principal component and binary valence labels, for each model and language. The last row is the median over the 14 languages. Darker cells mark higher $|r|$.}
\label{tab:within-affect-corr}
\end{table*}

\subsection{Geometry Across Languages and Scales}
\label{app:language_geometry_details}

\begin{figure*}
    \centering
    \includegraphics[width=\linewidth]{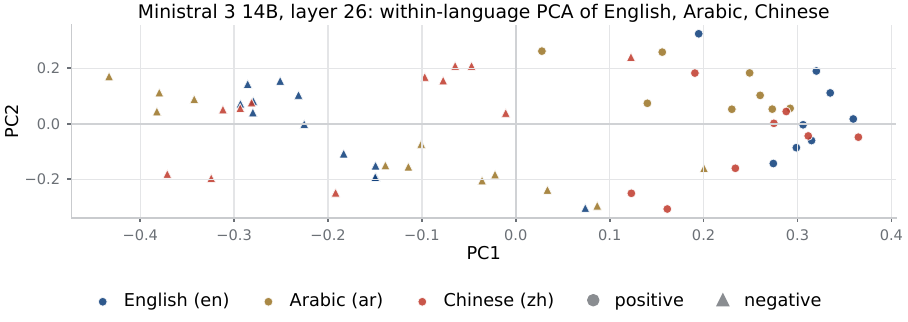}
    \caption{Within-language PCA of the emotion vectors of English, Arabic, and Chinese at the target layer of Ministral-3 14B. Each language is projected on its own axes and the three projections are overlaid. Triangles mark negative and circles positive emotions.}
    \label{fig:pca-three-ling}
\end{figure*}

\begin{figure*}[t]
    \centering
    \includegraphics[width=\linewidth]{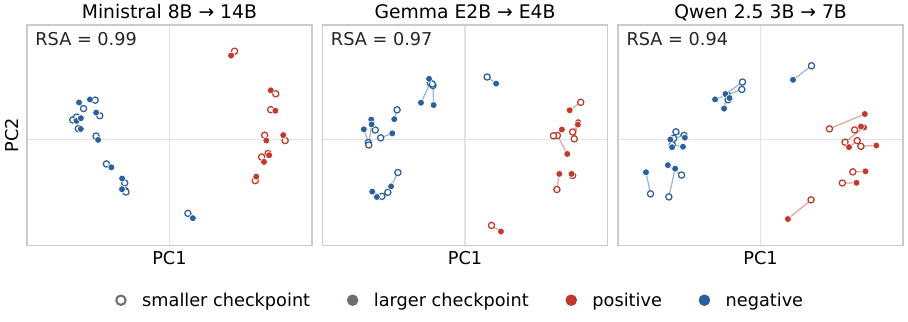}
    \caption{English emotion vectors of the two checkpoints of each family sampled at two scales. Each checkpoint is projected on its own PCA axes, the axes are aligned by direction, and no scale normalization is applied.}
    \label{fig:family-overlay-en}
\end{figure*}

Figure~\ref{fig:pca-three-ling} overlays the within-language PCA projections of English, Arabic, and Chinese in Ministral-3 14B, and Figure~\ref{fig:family-overlay-en} overlays the English projections of the two checkpoints of each family. In every projection, the first principal component separates positive from negative emotions.

\subsection{Variance Decomposition}
\label{app:variance-decomposition}

Table~\ref{tab:variance-decomposition} decomposes the 280 target-layer emotion vectors of each model, one per language and emotion. The design is fully crossed, so the language share, the emotion share, and the residual sum to one. Language accounts for $61\%$ to $78\%$ of the variance, and after each language's mean is subtracted, emotion accounts for $43\%$ to $66\%$. Across the ten models, the language share and the direct transfer retention of Table~\ref{tab:probe-summary} are rank-inverted, with Spearman $\rho=-0.81$.
\begin{table}[t]
\centering
\footnotesize
\setlength{\tabcolsep}{4pt}
\begin{tabular}{l cccc cc}
\toprule
 & \multicolumn{4}{c}{raw} & \multicolumn{2}{c}{\langcal{}} \\
\cmidrule(lr){2-5}\cmidrule(lr){6-7}
Model & $\eta^2_{\ell}$ & $\eta^2_{e}$ & $s_{\ell}$ & $s_{e}$ & $\eta^2_{e}$ & $s_{e}$ \\
\midrule
Ministral-3 14B & .63 & \cellcolor{steerhue!19}.24& .33 & .00 & \cellcolor{steerhue!52}\textcolor{white}{.65}& .25 \\
Ministral-3 8B & .61 & \cellcolor{steerhue!21}.26& .30 & .02 & \cellcolor{steerhue!53}\textcolor{white}{.66}& .28 \\
\midrule
Gemma-4 E4B & .64 & \cellcolor{steerhue!17}.21& .40 & $-.01$ & \cellcolor{steerhue!47}.59& .20 \\
Gemma-4 E2B & .71 & \cellcolor{steerhue!13}.16& .44 & $-.03$ & \cellcolor{steerhue!43}.54& .19 \\
\midrule
Qwen-2.5 7B & .63 & \cellcolor{steerhue!13}.16& .31 & $-.05$ & \cellcolor{steerhue!34}.43& .14 \\
Qwen-2.5 3B & .70 & \cellcolor{steerhue!14}.18& .33 & $-.02$ & \cellcolor{steerhue!47}.59& .21 \\
\midrule
Qwen-3 8B & .67 & \cellcolor{steerhue!17}.21& .34 & .00 & \cellcolor{steerhue!50}.63& .24 \\
Qwen-3 4B & .69 & \cellcolor{steerhue!14}.18& .34 & $-.02$ & \cellcolor{steerhue!48}.60& .21 \\
Qwen-3 1.7B & .72 & \cellcolor{steerhue!13}.16& .36 & $-.02$ & \cellcolor{steerhue!46}.58& .20 \\
Qwen-3 0.6B & .78 & \cellcolor{steerhue!10}.12& .39 & $-.04$ & \cellcolor{steerhue!42}.52& .16 \\
\bottomrule
\end{tabular}
\caption{Variance share $\eta^2$ and silhouette $s$ of the target-layer emotion vectors by language $\ell$ and emotion $e$, raw and after subtracting each language's mean. Darker cells mark a larger emotion share.}
\label{tab:variance-decomposition}
\end{table}

\subsection{Cross-Language RSA}
\label{app:rsa-matrix}
\label{app:layerwise-rsa}

\begin{figure*}[t]
  \centering
  \includegraphics[width=\linewidth]{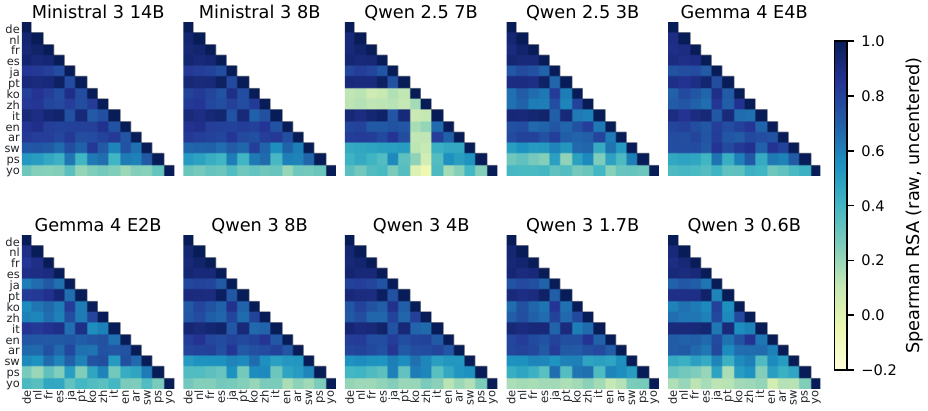}
  \caption{Cross-language RSA at the target layer of all ten models. Every panel uses the Ministral-3 14B language order and the same color scale. Only the lower triangle is drawn.}
  \label{fig:rsa-panel}
  \label{fig:rsa-panel-all}
\end{figure*}

Figure~\ref{fig:rsa-panel} shows the RSA of every language pair at the target layer for all ten models, in the \mbox{Ministral-3} 14B language order. To test the choice of layer, Table~\ref{tab:layerwise-rsa} recomputes the median RSA over the 91 pairs at every layer. The target layer is above or within $0.03$ of the median beyond relative depth $0.3$ in every model and within $0.06$ of the best layer in seven. The two Gemma models peak earlier and fall $0.07$ and $0.15$ below their best layers, and Qwen-2.5 7B falls $0.09$ below.

\begin{table}[t]
\centering
\footnotesize
\setlength{\tabcolsep}{3.6pt}
\begin{tabular}{@{}l cc cc c@{}}
\toprule
 & \multicolumn{2}{c}{Target layer} & \multicolumn{2}{c}{Best layer} & Depth $\geq .3$ \\
\cmidrule(lr){2-3}\cmidrule(lr){4-5}\cmidrule(l){6-6}
Model & Depth & RSA & Depth & RSA & RSA \\
\midrule
Ministral-3 14B & .67 & .76 & .54 & .79 & .76 \\
Ministral-3 8B & .67 & .76 & .64 & .77 & .76 \\
\midrule
Gemma-4 E4B & .68 & .73 & .39 & .81 & .69 \\
Gemma-4 E2B & .68 & .65 & .53 & .80 & .65 \\
\midrule
Qwen-2.5 7B & .67/.85 & .45 & .89 & .54 & .48 \\
Qwen-2.5 3B & .54 & .65 & .94 & .71 & .68 \\
\midrule
Qwen-3 8B & .69 & .72 & .54 & .74 & .71 \\
Qwen-3 4B & .69 & .72 & .63 & .73 & .70 \\
Qwen-3 1.7B & .67 & .68 & .56 & .70 & .68 \\
Qwen-3 0.6B & .67 & .60 & .70 & .62 & .57 \\
\bottomrule
\end{tabular}
\caption{Median cross-language RSA over the 91 language pairs at the target layer, at the best layer, and over all layers beyond relative depth $0.3$. Depth is $l/(L-1)$.}
\label{tab:layerwise-rsa}
\end{table}

\subsection{Subword Fertility}
\label{app:fertility-rsa}

Fertility $f_{m,\ell}$ is the mean number of tokens per sentence that the tokenizer of model $m$ produces on the 1{,}012 parallel FLORES-200 devtest sentences of language $\ell$~\citep{nllb2022}, divided by the English mean, without special tokens, padding, or truncation. Yoruba, Pashto, and Swahili have the highest fertility for every tokenizer. Yoruba is highest for Ministral and Gemma and Pashto for Qwen. For each language pair $(a,b)$, we correlate the fertility gap $|f_{m,a}-f_{m,b}|$ with the pair's RSA by Spearman correlation and test it with 10k permutations of the language labels. As a per-language check, we correlate each language's fertility with its mean RSA to the other 13 languages.

Table~\ref{tab:fertility-rsa} reports both analyses for all ten models, and Figure~\ref{fig:fertility-rsa} in Section~\ref{sec:fertility} shows the 91 pairs of Ministral-3 14B. The pairwise correlation is significant in all ten models, also without Yoruba, and in nine of them without both Yoruba and Swahili, with Qwen-2.5 7B the exception. The per-language correlation is not significant in any model.

\begin{table}[t]
\centering
\footnotesize
\setlength{\tabcolsep}{3.1pt}
\begin{tabular}{l ccc c}
\toprule
 & \multicolumn{3}{c}{pairwise $\rho$ (Mantel $p$)} & per-lang. \\
\cmidrule(lr){2-4}\cmidrule(lr){5-5}
Model & all & excl.\ yo & excl.\ yo,sw & $\rho$ \\
\midrule
Ministral-3 14B & $-.77^{**}$ & $-.64^{**}$ & $-.52^{*}$ & $-.30$ \\
Ministral-3 8B & $-.77^{**}$ & $-.64^{**}$ & $-.50^{*}$ & $-.33$ \\
\midrule
Gemma-4 E4B & $-.66^{**}$ & $-.47^{**}$ & $-.58^{**}$ & $-.17$ \\
Gemma-4 E2B & $-.66^{**}$ & $-.49^{**}$ & $-.53^{**}$ & $-.42$ \\
\midrule
Qwen-2.5 7B & $-.44^{*}$ & $-.43^{*}$ & $-.42$ & $-.26$ \\
Qwen-2.5 3B & $-.76^{**}$ & $-.69^{**}$ & $-.68^{**}$ & $-.45$ \\
\midrule
Qwen-3 8B & $-.73^{**}$ & $-.66^{**}$ & $-.63^{**}$ & $-.45$ \\
Qwen-3 4B & $-.73^{**}$ & $-.66^{**}$ & $-.63^{**}$ & $-.41$ \\
Qwen-3 1.7B & $-.71^{**}$ & $-.63^{**}$ & $-.61^{**}$ & $-.51$ \\
Qwen-3 0.6B & $-.70^{**}$ & $-.61^{**}$ & $-.59^{**}$ & $-.52$ \\
\bottomrule
\end{tabular}
\caption{Spearman $\rho$ between the fertility gap and cross-language RSA over all 91 pairs and without Yoruba or Swahili, with Mantel $^{*}p<0.05$ and $^{**}p<0.01$. The last column uses each language's fertility.}
\label{tab:fertility-rsa}
\end{table}

\section{Additional Probing Results}
\label{app:probe-all-models}

\begin{figure*}[t]
    \centering
    \includegraphics[width=0.85\linewidth]{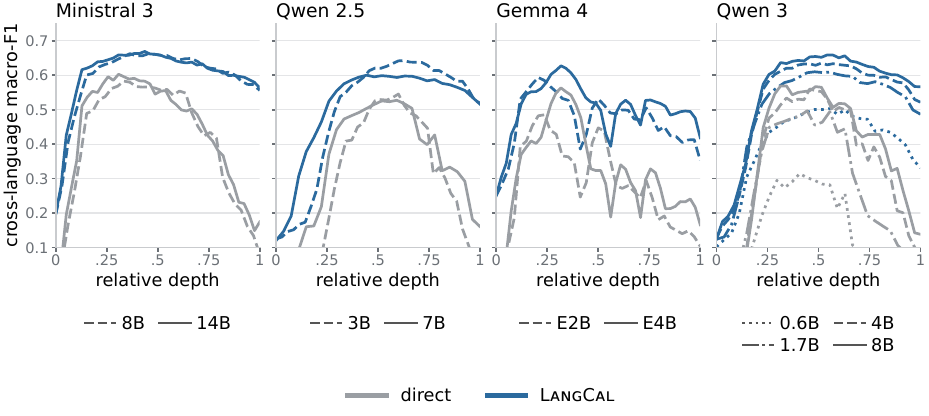}
    \caption{Median macro-F1 over the 182 cross-language pairs against relative depth, for every checkpoint of each family. Line style encodes scale and color encodes \langcal{}.}
    \label{fig:family-scale}
\end{figure*}

\begin{figure*}[p]
    \centering
    \includegraphics[width=\linewidth]{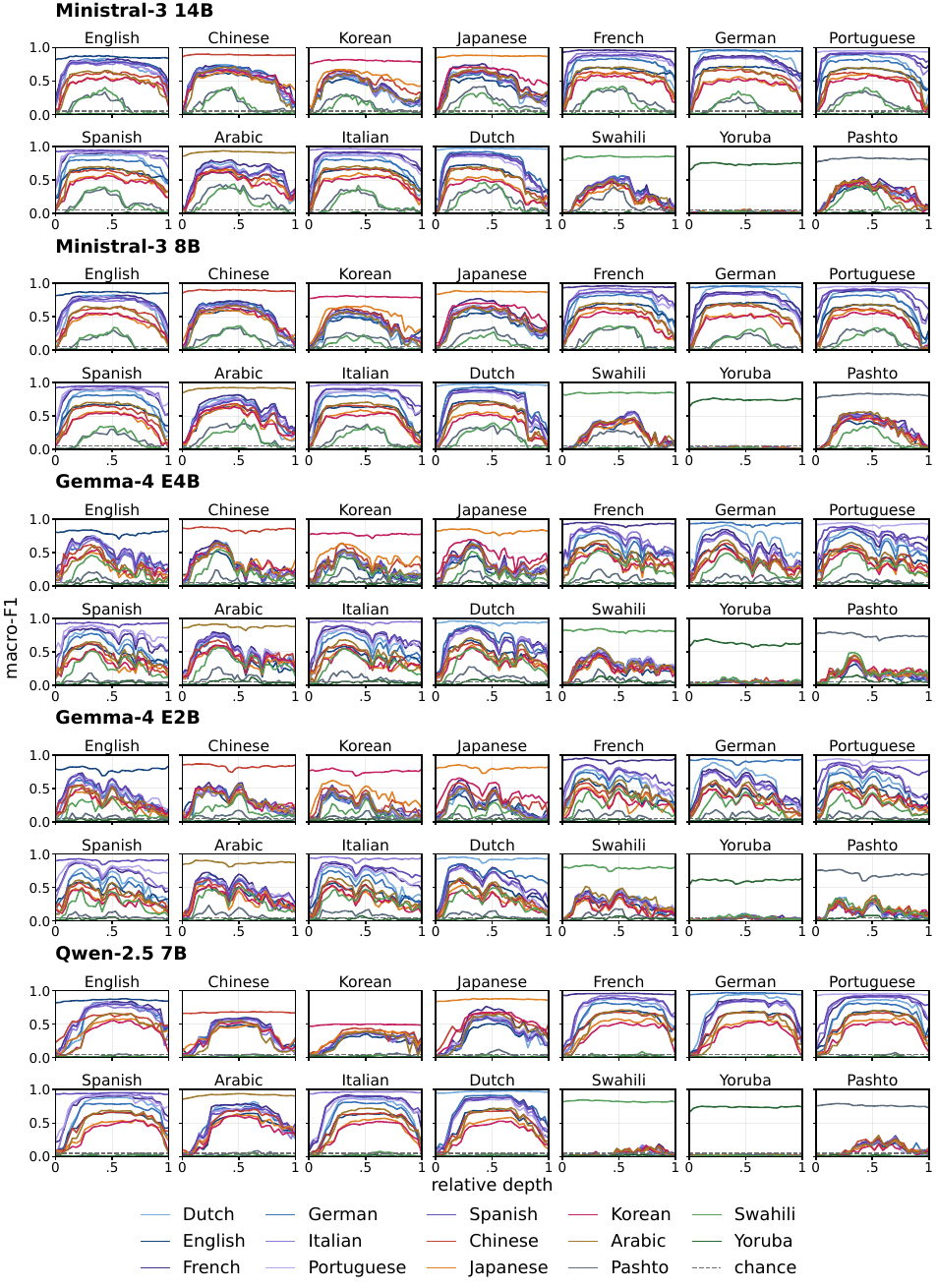}
    \caption{Layerwise cross-lingual probe transfer in Ministral-3 14B and 8B, Gemma-4 E4B and E2B, and Qwen-2.5 7B. Each panel is one training language and each curve one test language. The dashed line marks chance.}
    \label{fig:full-probe-all-1}
\end{figure*}

\begin{figure*}[p]
    \centering
    \includegraphics[width=\linewidth]{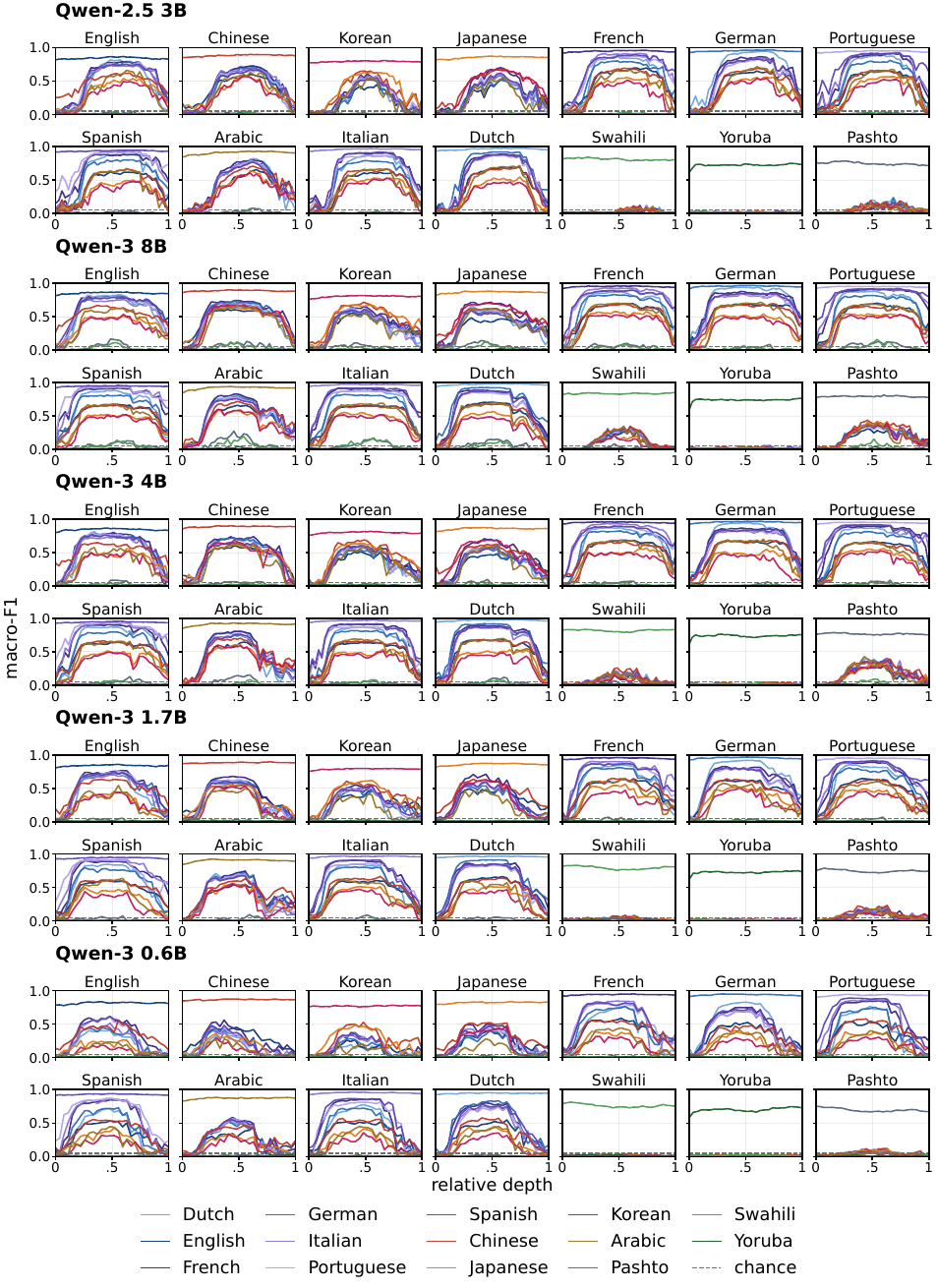}
    \caption{Layerwise probe transfer in Qwen-2.5 3B and Qwen-3 8B, 4B, 1.7B, and 0.6B, as in Figure~\ref{fig:full-probe-all-1}.}
    \label{fig:full-probe-all-2}
\end{figure*}

Figures~\ref{fig:full-probe-all-1} and~\ref{fig:full-probe-all-2} show the layerwise probe transfer of all ten models in the format of Figure~\ref{fig:layerwise-transfer}. Within-language macro-F1 at the middle layers is at least $0.60$ for Yoruba, Pashto, and Swahili in every model. Figure~\ref{fig:family-scale} shows the median cross-language transfer against relative depth for every checkpoint, with and without \langcal{}. Transfer peaks near relative depth $0.6$ in the Qwen models, $0.3$ in Ministral, and $0.25$ in Gemma, and \langcal{} raises every curve without moving its peak. Within Qwen-3, direct retention rises from $30\%$ at 0.6B to $50\%$ at 1.7B and to $57\%$ at 8B.

\section{Causal Steering Details}
\label{app:steering_details}

\subsection{Intervention and Decoding}
The intervention is applied at the output of decoder layers 24 to 26 of Ministral-3 14B, 21 to 23 of Qwen-3 8B, 15 to 17 of Qwen-2.5 7B, and 25 to 27 of Gemma-4 E4B, the three layers immediately below layers 27, 24, 18, and 28, respectively, which lie at about two thirds of each model's depth. The two Qwen models run in float16 and the other two in bfloat16. Fixed addition uses $\alpha\lVert h_l\rVert$ with $\alpha=0.1$ for every language, emotion, prompt, and layer. Generation is greedy in every condition, with a repetition penalty of $1.3$ and a block on repeated trigrams to prevent degenerate loops, at most 256 new tokens, and prompts truncated at 1024 tokens. Unlike activation extraction, the steering prompts are wrapped in the model's chat template.

\subsection{Prompts}
\label{app:steering_prompts}
Each prompt is a neutral story opening followed by a continuation instruction, both in the target language, and Table~\ref{tab:steering-prompts} shows the instruction for every language. The instruction asks for four to six sentences, forbids restating the opening, names no emotion, and states the expected language. The openings are translations of one shared English pool that is disjoint from the narratives used to estimate the directions. An LLM wrote 225 emotionally flat four-sentence story beginnings for this purpose, and an LLM judge rated how strongly each pulls a continuation toward an emotion. We rank the 200 least emotional, translate them like the other prompt material, and use the first 100 in every condition.

\begin{table*}[t]
\centering
\includegraphics{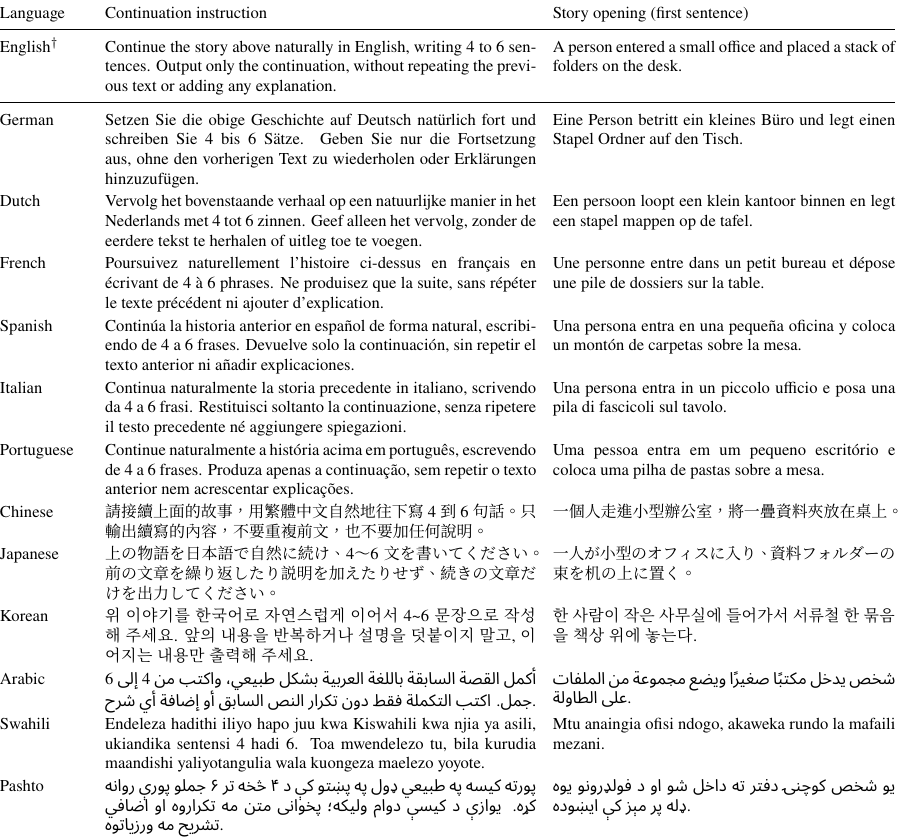}
\caption{Continuation instruction and the first sentence of the same story opening for each steering target, both in the target language. The English row, marked $^{\dagger}$, is a gloss and was never given to the model.}
\label{tab:steering-prompts}
\end{table*}

\subsection{Directions}
\label{app:steering-directions}
For each language, Table~\ref{tab:collinearity} reports the norm of the mean of the 20 unit raw directions, which is $1$ if all directions point the same way and $0$ if they cancel. The norm is $0.92$ to $0.93$ before \langcal{} and at most $0.06$ after. The removed mean component has a cosine of $0.68$ to $0.91$ between languages, and once it is projected out, the raw and \langcal{} directions agree at a cosine above $0.99$.

\begin{table}[h]
\centering
\footnotesize
\setlength{\tabcolsep}{4.7pt}
\begin{tabular}{@{}lccccccc@{}}
\toprule
 & en & zh & ko & ja & de & fr & ar \\
\midrule
Raw      & .934 & .921 & .926 & .928 & .924 & .917 & .931 \\
\langcal{} & .060 & .063 & .051 & .034 & .034 & .029 & .043 \\
\bottomrule
\end{tabular}
\caption{Norm of the mean of a language's 20 unit emotion directions, before and after \langcal{}.}
\label{tab:collinearity}
\end{table}

The rotated condition fits an orthogonal Procrustes map from all 20 English emotion vectors to their target-language counterparts, applied within the subspace spanned by the two inventories and as the identity outside it. The fitting set includes the steered emotion, so the rotation result is an upper bound for a map fitted without that emotion. Unlike the raw and \langcal{} directions, the map requires labeled emotion vectors in the target language.

\subsection{Closed-Loop Control}
\label{app:closed-loop}

The closed loop of Section~\ref{sec:closed-loop} replaces fixed addition with a correction that depends on the current activation. At each injection layer $l$ it uses the unit \langcal{} direction $\hat v_{e,l}$ estimated at that layer rather than at the target layer, taken from the target language in the same-language condition and from English in the cross-language condition. The setpoint is the normalized projection of the target language's training centroid $c_{e,l}$ for emotion $e$ onto that direction,
\[
\rho_{e,l}
=
\frac{c_{e,l}^{\top}\hat v_{e,l}}
{\lVert c_{e,l}\rVert},
\]
estimated once per target language, emotion, and layer. With $z_{e,l}(h)=h_l^{\top}\hat v_{e,l}/\lVert h_l\rVert$, every prompt and generated token is updated once per injection layer as
\[
h_l'
=
h_l
+
g\bigl(\rho_{e,l}-z_{e,l}(h)\bigr)
\lVert h_l\rVert\hat v_{e,l}.
\]
Gain $g=1$ moves a token to the setpoint, and $g=2$ reflects it across the setpoint, leaving tokens already there unchanged. The tables report $g=2$, and Table~\ref{tab:setpoint-gain} compares both gains. The setpoints use labeled target-language activations, and no auxiliary model is fitted.

\begin{table*}[t]
\centering
\footnotesize
\setlength{\tabcolsep}{5pt}
\begin{tabular}{@{}l ccc ccc ccc@{}}
\toprule
 & \multicolumn{3}{c}{Hit (\%)} & \multicolumn{3}{c}{Language (\%)} & \multicolumn{3}{c}{Fluency} \\
\cmidrule(lr){2-4}\cmidrule(lr){5-7}\cmidrule(lr){8-10}
Model & \textsc{LangCal} & $g{=}1$ & $g{=}2$ & \textsc{LangCal} & $g{=}1$ & $g{=}2$ & \textsc{LangCal} & $g{=}1$ & $g{=}2$ \\
\midrule
Ministral-3 14B & \cellcolor{steerhue!49}49& \cellcolor{steerhue!26}26& \cellcolor{steerhue!43}43& 98 & \cellcolor{losshue!2}97 & \cellcolor{losshue!2}97 & \cellcolor{losshue!5}4.01 & \cellcolor{losshue!3}4.09 & \cellcolor{losshue!8}3.91 \\
Qwen-3 8B & \cellcolor{steerhue!75}\textcolor{white}{75}& \cellcolor{steerhue!44}44& \cellcolor{steerhue!61}\textcolor{white}{61}& \cellcolor{losshue!4}94 & \cellcolor{losshue!4}94 & \cellcolor{losshue!17}88 & \cellcolor{losshue!8}3.75 & \cellcolor{losshue!13}3.60 & \cellcolor{losshue!30}3.03 \\
Qwen-2.5 7B & \cellcolor{steerhue!82}\textcolor{white}{82}& \cellcolor{steerhue!78}\textcolor{white}{78}& \cellcolor{steerhue!93}\textcolor{white}{93}& \cellcolor{losshue!2}87 & \cellcolor{losshue!4}86 & \cellcolor{losshue!34}72 & \cellcolor{losshue!3}3.53 & \cellcolor{losshue!10}3.31 & \cellcolor{losshue!27}2.75 \\
Gemma-4 E4B & \cellcolor{steerhue!18}18& \cellcolor{steerhue!12}12& \cellcolor{steerhue!13}13& 98 & 98 & 98 & \cellcolor{losshue!4}4.32 & \cellcolor{losshue!1}4.42 & \cellcolor{losshue!1}4.41 \\
\bottomrule
\end{tabular}
\caption{The closed loop at gains 1 and 2 against \langcal{} fixed addition under cross-language steering, averaged over each model's gated targets. Blue grows with the hit rate and amber with the loss from no intervention.}
\label{tab:setpoint-gain}
\end{table*}

\subsection{Evaluation}

\paragraph{Judge.}
Generations are scored by GPT-OSS-120B at temperature 0, which sees only the text and returns the dominant emotion, whether the text is in the requested language, and a fluency rating from one to five. Most verdicts come from the model hosted on NVIDIA NIM. After its retirement from NIM on 2026-09-03, the remaining Qwen-3 8B runs and all Qwen-2.5 7B runs were scored with the same open weights served locally with vLLM, using the same prompt and decoding settings. On 312 generations already scored by the hosted model, the local model agrees on $99.3\%$ of hit decisions, $93.9\%$ of emotion labels, and $98.1\%$ of language verdicts, and a repeat before the Qwen-2.5 7B runs gives $99.0\%$, $94.2\%$, and $98.1\%$. On 142 generations of a partially judged Qwen-3 8B closed-loop run, hit agreement is $92.1\%$. A second judge from a different developer, Nemotron-3 Ultra 550B-A55B, re-scored the twelve Qwen-3 8B \langcal{} runs, 15{,}337 generations, with the same prompt. It agrees with GPT-OSS-120B on $94.8\%$ of hit decisions, $86.5\%$ of emotion labels, and $89.4\%$ of language verdicts, gives a mean lift of $0.72$ against $0.71$ over the ten gated targets, and ranks the languages almost identically, with Spearman $\rho=0.93$.

\paragraph{Statistics.}
Comparisons are paired by language, prompt, and emotion, with two-sided $95\%$ percentile intervals from a bootstrap over prompts within each language that resamples the four emotions of a prompt together. Table~\ref{tab:steering-ci} gives the paired differences for all models. With \langcal{}, the English direction steers about as well as each target language's own direction. It is ahead by $0.025$ in Ministral-3 14B, where the raw direction trails by $0.030$, and trails by $0.079$ only in Qwen-2.5 7B.

\begin{table*}[t]
\centering
\footnotesize
\setlength{\tabcolsep}{6pt}
\renewcommand{\arraystretch}{1.1}
\begin{tabular}{@{}l cccc@{}}
\toprule
 & Ministral-3 14B & Qwen-3 8B & Qwen-2.5 7B & Gemma-4 E4B \\
Paired observations & 4{,}800 & 4{,}400 & 3{,}600 & 4{,}800 \\
\midrule
\multicolumn{5}{@{}l}{\emph{Cross-language hit rate, difference between arms}} \\
\langcal{} $-$ Raw & $+.249$ {\scriptsize$[.234,.265]$} & $+.254$ {\scriptsize$[.236,.270]$} & $+.058$ {\scriptsize$[.043,.074]$} & $+.013$ {\scriptsize$[.004,.022]$} \\
\langcal{} $-$ Rotated & $+.223$ {\scriptsize$[.205,.239]$} & $+.275$ {\scriptsize$[.258,.293]$} & $+.041$ {\scriptsize$[.024,.056]$} & \textcolor{gray}{$+.009$ {\scriptsize$[.000,.019]$}} \\
Rotated $-$ Raw & $+.027$ {\scriptsize$[.012,.042]$} & $-.021$ {\scriptsize$[-.039,-.003]$} & \textcolor{gray}{$+.018$ {\scriptsize$[-.001,.037]$}} & \textcolor{gray}{$+.004$ {\scriptsize$[-.004,.012]$}} \\
Closed loop $-$ \langcal{} & $-.063$ {\scriptsize$[-.078,-.049]$} & $-.138$ {\scriptsize$[-.151,-.125]$} & $+.110$ {\scriptsize$[.098,.122]$} & $-.054$ {\scriptsize$[-.063,-.046]$} \\
\midrule
\multicolumn{5}{@{}l}{\emph{Cross-language minus same-language hit rate}} \\
Raw & $-.030$ {\scriptsize$[-.047,-.015]$} & $-.028$ {\scriptsize$[-.045,-.010]$} & $-.044$ {\scriptsize$[-.061,-.027]$} & \textcolor{gray}{$-.004$ {\scriptsize$[-.012,.004]$}} \\
Rotated & \textcolor{gray}{$+.004$ {\scriptsize$[-.010,.018]$}} & $-.038$ {\scriptsize$[-.055,-.022]$} & $-.032$ {\scriptsize$[-.048,-.015]$} & \textcolor{gray}{$-.001$ {\scriptsize$[-.008,.007]$}} \\
Closed loop & $-.046$ {\scriptsize$[-.060,-.032]$} & $-.014$ {\scriptsize$[-.027,-.001]$} & $+.028$ {\scriptsize$[.018,.039]$} & \textcolor{gray}{$.000$ {\scriptsize$[-.007,.007]$}} \\
\langcal{} & $+.025$ {\scriptsize$[.009,.041]$} & \textcolor{gray}{$+.012$ {\scriptsize$[-.003,.026]$}} & $-.079$ {\scriptsize$[-.090,-.066]$} & \textcolor{gray}{$-.007$ {\scriptsize$[-.015,.001]$}} \\
\bottomrule
\end{tabular}
\caption{Paired differences in steering hit rate over each model's gated targets, with 95\% bootstrap intervals in brackets. Gray entries have intervals that include zero.}
\label{tab:steering-ci}
\end{table*}

\paragraph{Unparseable Verdicts.}
The judge initially returned an unparseable response for $5.2\%$ of the Ministral-3 14B generations because of request rate limiting, and re-running them with a larger token budget and lower concurrency leaves $0.05\%$. Without that repair pass, the rate is $1.2\%$ to $2.4\%$ per arm for Qwen-3 8B and Gemma-4 E4B, and it is below $0.1\%$ for Qwen-2.5 7B. An unparseable verdict counts as a miss in the hit rate and is left out of fluency and language validity.

\section{Causal Steering Results}
\label{app:steering-results}

\subsection{Ministral-3 14B per Language}
Table~\ref{tab-steering-appendix} gives the conditions omitted from Table~\ref{tab-steering-results}. The negated direction reaches a hit rate of at most $0.03$ in every language and arm where it is defined, against a no-intervention rate of $0.07$. Swahili fluency is $1.5$ to $2.0$ and Pashto fluency $2.4$ to $3.0$ under every arm. Rotation lowers language validity below Raw in seven of the twelve targets.

\begin{table*}[t]
\centering
\footnotesize
\setlength{\tabcolsep}{2.9pt}
\renewcommand{\arraystretch}{1.1}
\begin{tabular}{@{}l c ccc ccccc ccccc@{}}
\toprule
 & & \multicolumn{3}{c}{Negated, max} & \multicolumn{5}{c}{Fluency (1 to 5)} & \multicolumn{5}{c}{Language validity} \\
\cmidrule(lr){3-5}\cmidrule(lr){6-10}\cmidrule(lr){11-15}
Model & $n$ & Raw & Rot. & \langcal{} & None & Raw & Rot. & Closed & \langcal{} & None & Raw & Rot. & Closed & \langcal{} \\
\midrule
Qwen-3 8B & 11 & .02 & .03 & .02 & 4.03 & \cellcolor{losshue!4}3.90 & \cellcolor{losshue!6}3.82 & \cellcolor{losshue!30}3.03 & \cellcolor{losshue!8}3.75 & .96 & \cellcolor{losshue!2}.95 & \cellcolor{losshue!10}.91 & \cellcolor{losshue!17}.88 & \cellcolor{losshue!4}.94 \\
Qwen-2.5 7B & 9 & .00 & .00 & .00 & 3.64 & 3.71 & 3.77 & \cellcolor{losshue!27}2.75 & \cellcolor{losshue!3}3.53 & .88 & .93 & .96 & \cellcolor{losshue!34}.72 & \cellcolor{losshue!2}.87 \\
Gemma-4 E4B & 12 & .07 & .04 & .04 & 4.44 & \cellcolor{losshue!5}4.28 & \cellcolor{losshue!6}4.24 & \cellcolor{losshue!1}4.41 & \cellcolor{losshue!4}4.32 & .98 & .98 & .98 & .98 & .98 \\
\bottomrule
\end{tabular}
\caption{Conditions omitted from Table~\ref{tab:steering-models} for the three replication models, as in Table~\ref{tab-steering-appendix} but averaged over each model's $n$ gated targets. The negated columns give the highest hit rate over targets, and Closed is the closed loop. Amber grows with the loss from no intervention.}
\label{tab:steering-quality-models}
\label{tab-steering-appendix-Qwen2.5-7B-Instruct}
\end{table*}

\begin{table*}[t]
\centering
\footnotesize
\setlength{\tabcolsep}{3.3pt}
\renewcommand{\arraystretch}{1.1}
\begin{tabular}{@{}l rrr rrrrr rrrrr@{}}
\toprule
 & \multicolumn{3}{c}{Negated direction} & \multicolumn{5}{c}{Fluency (1 to 5)} & \multicolumn{5}{c}{Language validity} \\
\cmidrule(lr){2-4}\cmidrule(lr){5-9}\cmidrule(lr){10-14}
Target & Raw & Rot. & \langcal{} & None & Raw & Rot. & Closed loop & \langcal{} & None & Raw & Rot. & Closed loop & \langcal{} \\
\midrule
fr & .01 & .02 & .00 & 4.54 & \cellcolor{losshue!6}4.35 & \cellcolor{losshue!7}4.32 & \cellcolor{losshue!8}4.29 & \cellcolor{losshue!4}4.41 & 1.00 & 1.00 & \cellcolor{losshue!4}.98 & 1.00 & 1.00 \\
it & .02 & .01 & .01 & 4.54 & \cellcolor{losshue!5}4.37 & \cellcolor{losshue!5}4.39 & \cellcolor{losshue!8}4.29 & \cellcolor{losshue!3}4.44 & 1.00 & 1.00 & 1.00 & 1.00 & 1.00 \\
zh & .01 & .01 & .01 & 4.69 & \cellcolor{losshue!2}4.62 & \cellcolor{losshue!20}4.03 & \cellcolor{losshue!9}4.39 & \cellcolor{losshue!3}4.60 & .95 & \cellcolor{losshue!2}.94 & \cellcolor{losshue!36}.78 & \cellcolor{losshue!6}.92 & .95 \\
es & .01 & .01 & .00 & 4.65 & \cellcolor{losshue!5}4.48 & \cellcolor{losshue!4}4.51 & \cellcolor{losshue!6}4.44 & \cellcolor{losshue!4}4.53 & 1.00 & 1.00 & 1.00 & 1.00 & 1.00 \\
de & .03 & .00 & .01 & 4.35 & \cellcolor{losshue!5}4.19 & \cellcolor{losshue!8}4.08 & \cellcolor{losshue!9}4.05 & \cellcolor{losshue!4}4.21 & 1.00 & 1.00 & 1.00 & 1.00 & 1.00 \\
pt & .01 & .01 & .01 & 4.62 & \cellcolor{losshue!6}4.43 & \cellcolor{losshue!7}4.38 & \cellcolor{losshue!8}4.35 & \cellcolor{losshue!3}4.51 & 1.00 & 1.00 & 1.00 & 1.00 & 1.00 \\
nl & .01 & .01 & .01 & 3.95 & \cellcolor{losshue!7}3.73 & \cellcolor{losshue!21}3.26 & \cellcolor{losshue!11}3.60 & \cellcolor{losshue!5}3.78 & 1.00 & \cellcolor{losshue!2}.99 & \cellcolor{losshue!29}.86 & \cellcolor{losshue!2}.99 & 1.00 \\
ja & .01 & .00 & .01 & 4.45 & \cellcolor{losshue!6}4.25 & \cellcolor{losshue!25}3.61 & \cellcolor{losshue!8}4.19 & \cellcolor{losshue!8}4.18 & .99 & \cellcolor{losshue!8}.95 & \cellcolor{losshue!48}.76 & .99 & \cellcolor{losshue!4}.97 \\
ar & .00 & .01 & .01 & 4.44 & \cellcolor{losshue!4}4.30 & \cellcolor{losshue!20}3.78 & \cellcolor{losshue!7}4.22 & \cellcolor{losshue!6}4.23 & .99 & .99 & \cellcolor{losshue!27}.86 & .99 & \cellcolor{losshue!2}.98 \\
ko & .01 & .01 & .01 & 4.63 & \cellcolor{losshue!5}4.47 & \cellcolor{losshue!14}4.17 & \cellcolor{losshue!9}4.33 & \cellcolor{losshue!9}4.33 & 1.00 & \cellcolor{losshue!2}.99 & \cellcolor{losshue!17}.92 & \cellcolor{losshue!4}.98 & \cellcolor{losshue!2}.99 \\
sw & .01 & .00 & .00 & 2.10 & \cellcolor{losshue!18}1.51 & \cellcolor{losshue!5}1.92 & \cellcolor{losshue!2}2.03 & \cellcolor{losshue!3}2.00 & .94 & \cellcolor{losshue!97}.48 & \cellcolor{losshue!17}.86 & \cellcolor{losshue!2}.93 & \cellcolor{losshue!10}.89 \\
ps & .03 & .01 & .01 & 3.13 & \cellcolor{losshue!8}2.87 & \cellcolor{losshue!22}2.41 & \cellcolor{losshue!12}2.72 & \cellcolor{losshue!5}2.95 & .90 & \cellcolor{losshue!8}.86 & \cellcolor{losshue!19}.81 & \cellcolor{losshue!21}.80 & .93 \\
\midrule
Mean & .02 & .01 & .01 & 4.18 & \cellcolor{losshue!7}3.96 & \cellcolor{losshue!13}3.74 & \cellcolor{losshue!8}3.91 & \cellcolor{losshue!5}4.01 & .98 & \cellcolor{losshue!10}.93 & \cellcolor{losshue!17}.90 & \cellcolor{losshue!2}.97 & .98 \\
\bottomrule
\end{tabular}
\caption{Conditions omitted from Table~\ref{tab-steering-results} for Ministral-3 14B under cross-language steering. The negated direction is $-\hat v_e$, and \emph{None} is no intervention. Amber grows with the loss from no intervention.}
\label{tab-steering-appendix}
\end{table*}

\subsection{Injection Strength}
\label{app:alpha-ablation}

The advantage of \langcal{} at $\alpha=0.1$ could reflect how strongly each direction pushes rather than what it encodes, so Section~\ref{sec:centered-steering} repeats the cross-language raw and \langcal{} arms of Ministral-3 14B at $\alpha=0.05$, $0.2$, and $0.3$. All other settings follow Table~\ref{tab-steering-results}, and each cell of Table~\ref{tab:alpha-ablation} averages the 12 gated targets with 400 continuations per target. In Table~\ref{tab:alpha-ablation}, $\alpha=0$ is no intervention, $\dagger$ marks the strength of Table~\ref{tab-steering-results}, the hit rate and language validity are in percent, and fluency is the judge's one-to-five rating.

\langcal{} exceeds the raw direction in hit rate by $0.071$, $0.249$, $0.317$, and $0.205$ from $\alpha=0.05$ to $0.3$, and every 95\% interval lies above zero. The raw direction at $\alpha=0.2$ exceeds \langcal{} at $\alpha=0.1$ by only $0.022$, $[0.005,0.039]$. Intervals come from the prompt bootstrap of Appendix~\ref{app:steering_details}.

The new strengths run in \texttt{float16} because the additional GPUs lack \texttt{bfloat16} support. Rerunning $\alpha=0.1$ in \texttt{float16} for Chinese and French changes the hit rate by at most $0.04$. The no-intervention continuations are shared with the original runs, and rescoring 2{,}400 of them with the same judge reproduces $98.5\%$ of the hit decisions.

\begin{table*}[t]
\centering
\begin{subtable}[t]{0.44\linewidth}
\centering
\footnotesize
\setlength{\tabcolsep}{1.2pt}
\renewcommand{\arraystretch}{1.1}
\begin{tabular}{@{}l cc cccc@{}}
\toprule
Model & $n$ & None & Raw & Rot. & Closed & \textsc{LangCal} \\
\midrule
\multicolumn{7}{@{}l}{\emph{Cross-language}} \\
Ministral-3 14B & 12 & 7 & \cellcolor{steerhue!24}24& \cellcolor{steerhue!27}27& \cellcolor{steerhue!43}43& \cellcolor{steerhue!49}49\\
Qwen-3 8B & 11 & 4 & \cellcolor{steerhue!50}50& \cellcolor{steerhue!48}48& \cellcolor{steerhue!61}\textcolor{white}{61}& \cellcolor{steerhue!75}\textcolor{white}{75}\\
Qwen-2.5 7B & 9 & 6 & \cellcolor{steerhue!76}\textcolor{white}{76}& \cellcolor{steerhue!78}\textcolor{white}{78}& \cellcolor{steerhue!93}\textcolor{white}{93}& \cellcolor{steerhue!82}\textcolor{white}{82}\\
Gemma-4 E4B & 12 & 9 & \cellcolor{steerhue!17}17& \cellcolor{steerhue!17}17& \cellcolor{steerhue!13}13& \cellcolor{steerhue!18}18\\
\midrule
\multicolumn{7}{@{}l}{\emph{Same-language}} \\
Ministral-3 14B & 12 & 7 & \cellcolor{steerhue!27}27& \cellcolor{steerhue!27}27& \cellcolor{steerhue!48}48& \cellcolor{steerhue!47}47\\
Qwen-3 8B & 11 & 4 & \cellcolor{steerhue!52}\textcolor{white}{52}& \cellcolor{steerhue!51}51& \cellcolor{steerhue!63}\textcolor{white}{63}& \cellcolor{steerhue!74}\textcolor{white}{74}\\
Qwen-2.5 7B & 9 & 6 & \cellcolor{steerhue!81}\textcolor{white}{81}& \cellcolor{steerhue!81}\textcolor{white}{81}& \cellcolor{steerhue!90}\textcolor{white}{90}& \cellcolor{steerhue!90}\textcolor{white}{90}\\
Gemma-4 E4B & 12 & 9 & \cellcolor{steerhue!18}18& \cellcolor{steerhue!17}17& \cellcolor{steerhue!13}13& \cellcolor{steerhue!19}19\\
\bottomrule
\end{tabular}
\caption{All four models}
\label{tab:steering-models}
\end{subtable}\hfill
\begin{subtable}[t]{0.55\linewidth}
\centering
\footnotesize
\setlength{\tabcolsep}{1.2pt}
\renewcommand{\arraystretch}{1.15}
\begin{tabular}{@{}ll *{11}{c} @{\hspace{7pt}}cc@{}}
\toprule
Direction & & fr & zh & pt & es & it & nl & ko & de & ja & ar & sw & Mean & $\Delta$ \\
\midrule
\multicolumn{2}{@{}l}{No intervention} & 7 & 4 & 4 & 4 & 5 & 2 & 4 & 2 & 3 & 2 & 6 & 4 & \\
\midrule
\multirow{2}{*}{Raw} & same & \cellcolor{steerhue!61}\textcolor{white}{58}& \cellcolor{steerhue!74}\textcolor{white}{70}& \cellcolor{steerhue!58}\textcolor{white}{56}& \cellcolor{steerhue!65}\textcolor{white}{62}& \cellcolor{steerhue!52}\textcolor{white}{50}& \cellcolor{steerhue!55}\textcolor{white}{52}& \cellcolor{steerhue!63}\textcolor{white}{60}& \cellcolor{steerhue!50}48& \cellcolor{steerhue!63}\textcolor{white}{60}& \cellcolor{steerhue!44}42& \cellcolor{steerhue!19}18& 52 &  \\
 & cross & \cellcolor{steerhue!55}\textcolor{white}{52}& \cellcolor{steerhue!62}\textcolor{white}{59}& \cellcolor{steerhue!55}\textcolor{white}{52}& \cellcolor{steerhue!59}\textcolor{white}{56}& \cellcolor{steerhue!57}\textcolor{white}{54}& \cellcolor{steerhue!49}47& \cellcolor{steerhue!54}\textcolor{white}{52}& \cellcolor{steerhue!55}\textcolor{white}{53}& \cellcolor{steerhue!64}\textcolor{white}{61}& \cellcolor{steerhue!48}46& \cellcolor{steerhue!14}14& 50 & \scriptsize$+46$ \\
\midrule
\multirow{2}{*}{Rotated} & same & \cellcolor{steerhue!60}\textcolor{white}{57}& \cellcolor{steerhue!73}\textcolor{white}{70}& \cellcolor{steerhue!58}\textcolor{white}{55}& \cellcolor{steerhue!64}\textcolor{white}{62}& \cellcolor{steerhue!51}48& \cellcolor{steerhue!54}\textcolor{white}{52}& \cellcolor{steerhue!62}\textcolor{white}{59}& \cellcolor{steerhue!50}48& \cellcolor{steerhue!61}\textcolor{white}{58}& \cellcolor{steerhue!43}42& \cellcolor{steerhue!16}15& 51 &  \\
 & cross & \cellcolor{steerhue!55}\textcolor{white}{53}& \cellcolor{steerhue!60}\textcolor{white}{57}& \cellcolor{steerhue!54}\textcolor{white}{51}& \cellcolor{steerhue!54}\textcolor{white}{52}& \cellcolor{steerhue!45}42& \cellcolor{steerhue!51}48& \cellcolor{steerhue!63}\textcolor{white}{60}& \cellcolor{steerhue!49}46& \cellcolor{steerhue!55}\textcolor{white}{52}& \cellcolor{steerhue!47}45& \cellcolor{steerhue!16}15& 48 & \scriptsize$+44$ \\
\midrule
\multirow{2}{*}{\shortstack[l]{Closed\\loop}} & same & \cellcolor{steerhue!94}\textcolor{white}{90}& \cellcolor{steerhue!88}\textcolor{white}{84}& \cellcolor{steerhue!78}\textcolor{white}{74}& \cellcolor{steerhue!89}\textcolor{white}{85}& \cellcolor{steerhue!82}\textcolor{white}{78}& \cellcolor{steerhue!79}\textcolor{white}{76}& \cellcolor{steerhue!38}36& \cellcolor{steerhue!82}\textcolor{white}{78}& \cellcolor{steerhue!36}34& \cellcolor{steerhue!53}\textcolor{white}{50}& \cellcolor{steerhue!2}2& 63 &  \\
 & cross & \cellcolor{steerhue!82}\textcolor{white}{78}& \cellcolor{steerhue!79}\textcolor{white}{75}& \cellcolor{steerhue!70}\textcolor{white}{67}& \cellcolor{steerhue!74}\textcolor{white}{71}& \cellcolor{steerhue!75}\textcolor{white}{71}& \cellcolor{steerhue!63}\textcolor{white}{60}& \cellcolor{steerhue!63}\textcolor{white}{60}& \cellcolor{steerhue!75}\textcolor{white}{72}& \cellcolor{steerhue!60}\textcolor{white}{57}& \cellcolor{steerhue!57}\textcolor{white}{54}& \cellcolor{steerhue!7}7& 61 & \scriptsize$+57$ \\
\midrule
\multirow{2}{*}{\textsc{LangCal} } & same & \cellcolor{steerhue!93}\textcolor{white}{89}& \cellcolor{steerhue!100}\textcolor{white}{96}& \cellcolor{steerhue!90}\textcolor{white}{86}& \cellcolor{steerhue!91}\textcolor{white}{87}& \cellcolor{steerhue!89}\textcolor{white}{85}& \cellcolor{steerhue!88}\textcolor{white}{84}& \cellcolor{steerhue!75}\textcolor{white}{72}& \cellcolor{steerhue!84}\textcolor{white}{80}& \cellcolor{steerhue!66}\textcolor{white}{63}& \cellcolor{steerhue!73}\textcolor{white}{69}& \cellcolor{steerhue!2}2& 74 &  \\
 & cross & \cellcolor{steerhue!94}\textcolor{white}{90}& \cellcolor{steerhue!93}\textcolor{white}{89}& \cellcolor{steerhue!92}\textcolor{white}{88}& \cellcolor{steerhue!91}\textcolor{white}{86}& \cellcolor{steerhue!88}\textcolor{white}{84}& \cellcolor{steerhue!85}\textcolor{white}{81}& \cellcolor{steerhue!81}\textcolor{white}{77}& \cellcolor{steerhue!79}\textcolor{white}{76}& \cellcolor{steerhue!73}\textcolor{white}{70}& \cellcolor{steerhue!72}\textcolor{white}{69}& \cellcolor{steerhue!16}16& \textbf{75} & \scriptsize$\bm{+71}$ \\
\bottomrule
\end{tabular}
\caption{Qwen-3 8B}
\label{tab-steering-results-Qwen3-8B}
\end{subtable}

\vspace{8pt}
\begin{subtable}[t]{0.467\linewidth}
\centering
\footnotesize
\setlength{\tabcolsep}{1.0pt}
\renewcommand{\arraystretch}{1.15}
\begin{tabular}{@{}ll *{9}{c} @{\hspace{5pt}}cc@{}}
\toprule
Direction & & es & it & fr & pt & de & zh & nl & ar & ja & Mean & $\Delta$ \\
\midrule
\multicolumn{2}{@{}l}{No intervention} & 11 & 7 & 8 & 10 & 6 & 5 & 5 & 1 & 6 & 6 & \\
\midrule
\multirow{2}{*}{Raw} & same & \cellcolor{steerhue!87}\textcolor{white}{87}& \cellcolor{steerhue!75}\textcolor{white}{75}& \cellcolor{steerhue!82}\textcolor{white}{82}& \cellcolor{steerhue!80}\textcolor{white}{80}& \cellcolor{steerhue!79}\textcolor{white}{79}& \cellcolor{steerhue!91}\textcolor{white}{91}& \cellcolor{steerhue!74}\textcolor{white}{74}& \cellcolor{steerhue!72}\textcolor{white}{72}& \cellcolor{steerhue!85}\textcolor{white}{85}& 81 &  \\
 & cross & \cellcolor{steerhue!81}\textcolor{white}{81}& \cellcolor{steerhue!76}\textcolor{white}{76}& \cellcolor{steerhue!82}\textcolor{white}{82}& \cellcolor{steerhue!73}\textcolor{white}{73}& \cellcolor{steerhue!74}\textcolor{white}{74}& \cellcolor{steerhue!82}\textcolor{white}{82}& \cellcolor{steerhue!74}\textcolor{white}{74}& \cellcolor{steerhue!73}\textcolor{white}{73}& \cellcolor{steerhue!72}\textcolor{white}{72}& 76 & \scriptsize$+70$ \\
\midrule
\multirow{2}{*}{Rotated} & same & \cellcolor{steerhue!88}\textcolor{white}{88}& \cellcolor{steerhue!78}\textcolor{white}{78}& \cellcolor{steerhue!82}\textcolor{white}{82}& \cellcolor{steerhue!82}\textcolor{white}{82}& \cellcolor{steerhue!80}\textcolor{white}{80}& \cellcolor{steerhue!92}\textcolor{white}{92}& \cellcolor{steerhue!71}\textcolor{white}{71}& \cellcolor{steerhue!71}\textcolor{white}{71}& \cellcolor{steerhue!85}\textcolor{white}{85}& 81 &  \\
 & cross & \cellcolor{steerhue!81}\textcolor{white}{81}& \cellcolor{steerhue!72}\textcolor{white}{72}& \cellcolor{steerhue!80}\textcolor{white}{80}& \cellcolor{steerhue!78}\textcolor{white}{78}& \cellcolor{steerhue!77}\textcolor{white}{77}& \cellcolor{steerhue!88}\textcolor{white}{88}& \cellcolor{steerhue!72}\textcolor{white}{72}& \cellcolor{steerhue!71}\textcolor{white}{71}& \cellcolor{steerhue!82}\textcolor{white}{82}& 78 & \scriptsize$+72$ \\
\midrule
\multirow{2}{*}{\shortstack[l]{Closed\\loop}} & same & \cellcolor{steerhue!95}\textcolor{white}{95}& \cellcolor{steerhue!95}\textcolor{white}{95}& \cellcolor{steerhue!94}\textcolor{white}{94}& \cellcolor{steerhue!98}\textcolor{white}{98}& \cellcolor{steerhue!90}\textcolor{white}{90}& \cellcolor{steerhue!100}\textcolor{white}{100}& \cellcolor{steerhue!92}\textcolor{white}{92}& \cellcolor{steerhue!79}\textcolor{white}{79}& \cellcolor{steerhue!71}\textcolor{white}{71}& 90 &  \\
 & cross & \cellcolor{steerhue!97}\textcolor{white}{97}& \cellcolor{steerhue!98}\textcolor{white}{98}& \cellcolor{steerhue!96}\textcolor{white}{96}& \cellcolor{steerhue!97}\textcolor{white}{97}& \cellcolor{steerhue!84}\textcolor{white}{84}& \cellcolor{steerhue!96}\textcolor{white}{96}& \cellcolor{steerhue!91}\textcolor{white}{91}& \cellcolor{steerhue!88}\textcolor{white}{88}& \cellcolor{steerhue!91}\textcolor{white}{91}& \textbf{93} & \scriptsize$\bm{+87}$ \\
\midrule
\multirow{2}{*}{\textsc{LangCal} } & same & \cellcolor{steerhue!95}\textcolor{white}{95}& \cellcolor{steerhue!93}\textcolor{white}{93}& \cellcolor{steerhue!98}\textcolor{white}{98}& \cellcolor{steerhue!85}\textcolor{white}{85}& \cellcolor{steerhue!88}\textcolor{white}{88}& \cellcolor{steerhue!98}\textcolor{white}{98}& \cellcolor{steerhue!85}\textcolor{white}{85}& \cellcolor{steerhue!81}\textcolor{white}{81}& \cellcolor{steerhue!86}\textcolor{white}{86}& 90 &  \\
 & cross & \cellcolor{steerhue!88}\textcolor{white}{88}& \cellcolor{steerhue!84}\textcolor{white}{84}& \cellcolor{steerhue!83}\textcolor{white}{83}& \cellcolor{steerhue!83}\textcolor{white}{83}& \cellcolor{steerhue!82}\textcolor{white}{82}& \cellcolor{steerhue!82}\textcolor{white}{82}& \cellcolor{steerhue!80}\textcolor{white}{80}& \cellcolor{steerhue!78}\textcolor{white}{78}& \cellcolor{steerhue!78}\textcolor{white}{78}& 82 & \scriptsize$+76$ \\
\bottomrule
\end{tabular}
\caption{Qwen-2.5 7B}
\label{tab-steering-results-Qwen2.5-7B-Instruct}
\end{subtable}\hfill
\begin{subtable}[t]{0.531\linewidth}
\centering
\footnotesize
\setlength{\tabcolsep}{1.0pt}
\renewcommand{\arraystretch}{1.15}
\begin{tabular}{@{}ll *{12}{c} @{\hspace{5pt}}cc@{}}
\toprule
Direction & & sw & ar & de & ja & ko & pt & nl & fr & zh & es & it & ps & Mean & $\Delta$ \\
\midrule
\multicolumn{2}{@{}l}{No intervention} & 7 & 14 & 12 & 10 & 11 & 8 & 14 & 9 & 6 & 6 & 5 & 1 & 9 & \\
\midrule
\multirow{2}{*}{Raw} & same & \cellcolor{steerhue!62}\textcolor{white}{16}& \cellcolor{steerhue!86}\textcolor{white}{22}& \cellcolor{steerhue!74}\textcolor{white}{19}& \cellcolor{steerhue!77}\textcolor{white}{20}& \cellcolor{steerhue!83}\textcolor{white}{22}& \cellcolor{steerhue!81}\textcolor{white}{21}& \cellcolor{steerhue!75}\textcolor{white}{20}& \cellcolor{steerhue!62}\textcolor{white}{16}& \cellcolor{steerhue!69}\textcolor{white}{18}& \cellcolor{steerhue!55}\textcolor{white}{14}& \cellcolor{steerhue!68}\textcolor{white}{18}& \cellcolor{steerhue!15}4& 18 &  \\
 & cross & \cellcolor{steerhue!75}\textcolor{white}{20}& \cellcolor{steerhue!83}\textcolor{white}{22}& \cellcolor{steerhue!78}\textcolor{white}{20}& \cellcolor{steerhue!62}\textcolor{white}{16}& \cellcolor{steerhue!80}\textcolor{white}{21}& \cellcolor{steerhue!70}\textcolor{white}{18}& \cellcolor{steerhue!85}\textcolor{white}{22}& \cellcolor{steerhue!64}\textcolor{white}{17}& \cellcolor{steerhue!55}\textcolor{white}{14}& \cellcolor{steerhue!51}13& \cellcolor{steerhue!67}\textcolor{white}{18}& \cellcolor{steerhue!18}5& 17 & \scriptsize$+8$ \\
\midrule
\multirow{2}{*}{Rotated} & same & \cellcolor{steerhue!62}\textcolor{white}{16}& \cellcolor{steerhue!87}\textcolor{white}{22}& \cellcolor{steerhue!81}\textcolor{white}{21}& \cellcolor{steerhue!77}\textcolor{white}{20}& \cellcolor{steerhue!85}\textcolor{white}{22}& \cellcolor{steerhue!76}\textcolor{white}{20}& \cellcolor{steerhue!73}\textcolor{white}{19}& \cellcolor{steerhue!63}\textcolor{white}{16}& \cellcolor{steerhue!65}\textcolor{white}{17}& \cellcolor{steerhue!57}\textcolor{white}{15}& \cellcolor{steerhue!67}\textcolor{white}{18}& \cellcolor{steerhue!15}4& 17 &  \\
 & cross & \cellcolor{steerhue!73}\textcolor{white}{19}& \cellcolor{steerhue!81}\textcolor{white}{21}& \cellcolor{steerhue!77}\textcolor{white}{20}& \cellcolor{steerhue!65}\textcolor{white}{17}& \cellcolor{steerhue!79}\textcolor{white}{20}& \cellcolor{steerhue!69}\textcolor{white}{18}& \cellcolor{steerhue!82}\textcolor{white}{21}& \cellcolor{steerhue!62}\textcolor{white}{16}& \cellcolor{steerhue!60}\textcolor{white}{16}& \cellcolor{steerhue!60}\textcolor{white}{16}& \cellcolor{steerhue!72}\textcolor{white}{19}& \cellcolor{steerhue!26}7& 17 & \scriptsize$+9$ \\
\midrule
\multirow{2}{*}{\shortstack[l]{Closed\\loop}} & same & \cellcolor{steerhue!61}\textcolor{white}{16}& \cellcolor{steerhue!87}\textcolor{white}{22}& \cellcolor{steerhue!43}11& \cellcolor{steerhue!55}\textcolor{white}{14}& \cellcolor{steerhue!79}\textcolor{white}{20}& \cellcolor{steerhue!62}\textcolor{white}{16}& \cellcolor{steerhue!65}\textcolor{white}{17}& \cellcolor{steerhue!50}13& \cellcolor{steerhue!23}6& \cellcolor{steerhue!39}10& \cellcolor{steerhue!26}7& \cellcolor{steerhue!8}2& 13 &  \\
 & cross & \cellcolor{steerhue!58}\textcolor{white}{15}& \cellcolor{steerhue!61}\textcolor{white}{16}& \cellcolor{steerhue!59}\textcolor{white}{15}& \cellcolor{steerhue!50}13& \cellcolor{steerhue!59}\textcolor{white}{15}& \cellcolor{steerhue!62}\textcolor{white}{16}& \cellcolor{steerhue!65}\textcolor{white}{17}& \cellcolor{steerhue!56}\textcolor{white}{14}& \cellcolor{steerhue!32}8& \cellcolor{steerhue!43}11& \cellcolor{steerhue!41}11& \cellcolor{steerhue!12}3& 13 & \scriptsize$+4$ \\
\midrule
\multirow{2}{*}{\textsc{LangCal} } & same & \cellcolor{steerhue!88}\textcolor{white}{23}& \cellcolor{steerhue!93}\textcolor{white}{24}& \cellcolor{steerhue!83}\textcolor{white}{22}& \cellcolor{steerhue!76}\textcolor{white}{20}& \cellcolor{steerhue!82}\textcolor{white}{21}& \cellcolor{steerhue!83}\textcolor{white}{22}& \cellcolor{steerhue!87}\textcolor{white}{22}& \cellcolor{steerhue!77}\textcolor{white}{20}& \cellcolor{steerhue!56}\textcolor{white}{14}& \cellcolor{steerhue!61}\textcolor{white}{16}& \cellcolor{steerhue!65}\textcolor{white}{17}& \cellcolor{steerhue!28}7& 19 &  \\
 & cross & \cellcolor{steerhue!100}\textcolor{white}{26}& \cellcolor{steerhue!92}\textcolor{white}{24}& \cellcolor{steerhue!85}\textcolor{white}{22}& \cellcolor{steerhue!81}\textcolor{white}{21}& \cellcolor{steerhue!80}\textcolor{white}{21}& \cellcolor{steerhue!80}\textcolor{white}{21}& \cellcolor{steerhue!79}\textcolor{white}{20}& \cellcolor{steerhue!68}\textcolor{white}{18}& \cellcolor{steerhue!56}\textcolor{white}{14}& \cellcolor{steerhue!55}\textcolor{white}{14}& \cellcolor{steerhue!53}\textcolor{white}{14}& \cellcolor{steerhue!18}5& \textbf{18} & \scriptsize$\bm{+10}$ \\
\bottomrule
\end{tabular}
\caption{Gemma-4 E4B}
\label{tab-steering-results-gemma-4-E4B-it}
\end{subtable}
\caption{Steering hit rates in percent. \textbf{(a)} Averages over each model's $n$ gated targets, with None the no-intervention rate, Rot.\ the rotated arm, and Closed the closed loop. \textbf{(b--d)} Per-language rates for the replication models as in Table~\ref{tab-steering-results}, with targets ordered by the \langcal{} cross rate. Shading grows with the hit rate.}
\label{tab:steering-replication}
\end{table*}

\subsection{Replication Across Models}
\label{app:steering-replication}
We repeat the four steering arms on Qwen-3 8B, Qwen-2.5 7B, and Gemma-4 E4B with the same prompts, emotions, judge, and estimators. Table~\ref{tab:steering-models} summarizes all four models, Tables~\ref{tab-steering-results-Qwen3-8B} to~\ref{tab-steering-results-gemma-4-E4B-it} give the per-language hit rates, and Table~\ref{tab:steering-quality-models} gives the negated direction, fluency, and language validity averaged over targets. The language gate keeps 11 targets for Qwen-3 8B, which writes Pashto in $17\%$ and Yoruba in $4\%$ of its no-intervention continuations, 9 for Qwen-2.5 7B, which also falls below the gate for Swahili at $27\%$ and Korean at $35\%$, and 12 for Gemma-4 E4B and Ministral-3 14B, which drop only Yoruba.

Table~\ref{tab:steering-ci} gives the paired differences for these models. In Qwen-2.5 7B the closed loop stays ahead of \langcal{} fixed addition when only continuations in the requested language are counted, $0.95$ against $0.86$, and its language validity and fluency, $0.72$ and $2.75$, are lower than under no intervention or any fixed-addition direction.

{
\subsection{Steering Specificity}
\label{app:steering-specificity}

\paragraph{English to English.}
To measure how much steering is lost across languages, we also steered English generation with the English directions in Ministral-3 14B under the same settings. The lift over no intervention is $+0.31$ for the raw direction, $+0.33$ for the rotated one, $+0.67$ for \langcal{}, and $+0.81$ for the closed loop. Cross-language steering keeps $57\%$, $61\%$, $63\%$, and $44\%$ of these effects, so \langcal{} is both the strongest fixed direction and the one that transfers best.

\paragraph{All 20 Emotions.}
The main experiments steer four emotions that are far apart. To test whether \langcal{} also separates close emotions, we steered Ministral-3 14B with each of the 20 English directions, 100 openings per emotion, in four target languages, and let the judge choose among all 20 emotions, neutral, and other. Table~\ref{tab:steer20} shows that \langcal{} raises the exact-emotion hit rate two- to threefold over the raw direction, reaching $44\%$ to $70\%$ of the judge's own accuracy on labelled narratives. Within near-synonym pairs, \langcal{} continuations are told apart above chance for \textit{blissful} and \textit{happy} ($0.70$ to $0.78$ in a two-way choice), \textit{grateful} and \textit{loving} ($0.76$ to $0.90$), \textit{brooding} and \textit{gloomy} ($0.62$ to $0.85$), and \textit{afraid} and \textit{desperate} ($0.58$ to $0.87$). \textit{Anxious} and \textit{nervous} stay at chance, but the judge cannot separate them on labelled narratives either. The confusions of \langcal{} steering follow the geometry of its directions, with a Spearman correlation of $0.44$ to $0.68$ between how often one emotion is read as another and the cosine of their directions, against $0.11$ to $0.38$ for the raw directions.

\begin{table}[t]
\centering
\footnotesize
\setlength{\tabcolsep}{4pt}
\begin{tabular}{@{}l c cc cc@{}}
\toprule
 & Judge & \multicolumn{2}{c}{Exact hit} & \multicolumn{2}{c}{Cluster hit} \\
\cmidrule(lr){3-4}\cmidrule(l){5-6}
Target & ceiling & Raw & \langcal{} & Raw & \langcal{} \\
\midrule
en & .63 & .14 & \textbf{.44} & .25 & \textbf{.61} \\
zh & .59 & .11 & \textbf{.32} & .21 & \textbf{.48} \\
fr & .65 & .15 & \textbf{.40} & .25 & \textbf{.55} \\
ar & .54 & .11 & \textbf{.24} & .17 & \textbf{.33} \\
\bottomrule
\end{tabular}
\caption{Steering Ministral-3 14B with each of the 20 English directions. \emph{Exact hit} counts the injected emotion among 22 options, with chance near $0.05$ and a no-intervention rate of $0.04$ to $0.05$. \emph{Cluster hit} also accepts a near-synonym. \emph{Judge ceiling} is the judge's exact accuracy on labelled narratives of that language.}
\label{tab:steer20}
\end{table}

\paragraph{Alternative Directions.}
In English and Chinese we compared \langcal{} with the alternatives a generic or valence-only account would predict. Injecting only the component that all raw directions share labels $71\%$ to $72\%$ of continuations with a negative emotion, mostly \textit{anxious} or \textit{brooding}, so it carries a generic negative push rather than any one emotion. The valence axis, the first principal component of the directions, sets the valence of $81\%$ to $97\%$ of continuations but spreads them over many emotions, and a random direction behaves like no intervention. Removing the valence axis from the \langcal{} directions lowers the exact hit rate only from $0.44$ to $0.34$ in English and from $0.32$ to $0.26$ in Chinese, and among continuations judged to have the right valence, it names the injected emotion as often as full \langcal{}, $0.50$ against $0.48$ and $0.43$ against $0.39$. Contrastive directions between near-synonyms, such as \textit{anxious} minus \textit{nervous}, fail, with a hit rate of $0.05$ and $0.06$ against $0.34$ and $0.22$ for \langcal{} on the same 12 emotions, because near-synonyms nearly coincide and their difference is too small to steer.
}

{\section{Use of AI}
AI systems play several roles in this work, and we list them all here. Claude Opus~5 generated the list of 100 English topics. GPT-5.5 and Claude Opus~4.8 translated and cross-checked the topics, prompt templates, and emotion words, and the steering openings were written by an LLM and screened by an LLM judge. Gemma-4-31B-IT and GPT-OSS-120B wrote all narratives. GPT-OSS-120B judges every steering continuation, with Nemotron-3 Ultra as a second judge, and four decision models re-label the narratives and the steering continuations. NLLB-200 back-translates the prompt material and the low-resource narratives. We also used Claude and ChatGPT to refine the phrasing, clarity, and structure of the manuscript. The authors designed every experiment, verified all analyses, and take responsibility for every claim.}

\clearpage

\end{document}